\documentclass{article}

\usepackage[margin=1in]{geometry}
\usepackage{graphicx}
\usepackage[style=nature, minbibnames=1, maxbibnames=5]{biblatex}
\usepackage{amsmath,amsfonts,amssymb}
\usepackage{xcolor}
\usepackage{soul}
\usepackage{hyperref}
\hypersetup{
    colorlinks=true,                                 
    linkcolor=blue,
    filecolor=black,      
    urlcolor=blue,
    citecolor=blue,
}

\usepackage{booktabs}
\usepackage{multirow}
\usepackage[super]{nth}
\usepackage[misc]{ifsym}
\usepackage{pifont}
\usepackage{float}
\usepackage[font=footnotesize]{caption}
\usepackage[USenglish]{babel}
\usepackage{lineno}

\title{\textbf{AI-based classification and prioritization of melanocytic skin lesions from histopathology images}}
\author{Ruben T. Lucassen\,$^{1,2}$\textsuperscript{,\Letter}, Marjanna Romers\,$^{1}$, Pieter A. Valkema\,$^{3}$, Gerben E. Breimer\,$^{1}$,\\ Carlos A. Torres-Cabala\,$^{4}$, Victor G. Prieto\,$^{4}$, Anne M. R. Schrader\,$^{3}$,\\ Willeke A. M. Blokx\,$^{1, *}$, Mitko Veta\,$^{2, *}$}
\date{}

\begin{document}

\newcommand\nomarkerfootnote[1]{
  \begingroup
  \renewcommand\thefootnote{}\footnote{#1}%
  \addtocounter{footnote}{-1}%
  \endgroup
}

\newcommand{\red}[1]{\textcolor{red}{#1}}

\maketitle

\noindent $^{1}$~University Medical Center Utrecht, Utrecht, the Netherlands\\
$^{2}$~Eindhoven University of Technology, Eindhoven, the Netherlands\\
$^{3}$~Leiden University Medical Center, Leiden, the Netherlands\\
$^{4}$~University of Texas MD Anderson Cancer Center, Houston, TX, USA\\
$^{*}$~These authors contributed equally: Willeke A. M. Blokx and Mitko Veta\\

\noindent \textsuperscript{\Letter}~Corresponding author\\
Ruben T. Lucassen, MSc\\
Department of Pathology\\
University Medical Center Utrecht\\
Heidelberglaan 100, 3584 CX, Utrecht, the Netherlands\\
E-mail address: r.t.lucassen@umcutrecht.nl\\

\newpage

\section*{Abstract}
As the incidence of cutaneous melanoma continues to rise, pathologists face a growing caseload of melanocytic lesions requiring examination. With the ongoing transition to digital pathology, artificial intelligence (AI) has the potential to optimize workflows and support pathologists. Here we present AI models for predicting the subtype (24 classes plus co-occurring non-melanocytic pathologies) and diagnostic category (benign, intermediate, or malignant) of cutaneous melanocytic lesions from hematoxylin and eosin-stained whole slide images (WSIs). The models were developed and internally evaluated on 68,989 WSIs from 33,191 specimens collected at the University Medical Center Utrecht, the Netherlands. External evaluation was performed on 468 specimens from two centers. Using features extracted with the H-optimus-1 foundation model, subtype prediction reached a macro-averaged F$_1$-score of 0.59 (95\% CI, 0.55--0.62) and top-3 accuracy of 0.982 (95\% CI, 0.979--0.985) on the internal evaluation set, and diagnostic category prediction an F$_1$-score of 0.80 (95\% CI, 0.78--0.82) and accuracy of 0.931 (95\% CI, 0.925--0.937). For efficient clinical deployment, distilling H-optimus-1 into a smaller model with less than 2\% of its parameters enabled 43 times faster feature extraction, with a 0.04 (95\% CI, 0.01--0.07) decrease in macro-averaged F$_1$-score. In a worklist simulation, AI-guided prioritization allowed 96.2\% of malignant and 87.0\% of intermediate lesions to be examined within the first quarter of the specimens on the worklist, versus 25\% with random ordering, potentially enabling earlier ancillary testing and diagnosis.

\newpage

\section*{Introduction}
Cutaneous melanoma is the sixth most common cancer in the United States and the fifth most common cancer in the Netherlands.~\supercite{siegel2025cancer, IKNLdata} In 2025, approximately 105,000 individuals in the United States and 8,500 in the Netherlands were diagnosed with cutaneous melanoma. Its incidence has increased steadily over the last decades, and this trend is expected to continue as the population ages. Although survival of patients with metastatic melanoma has considerably improved following the introduction of immunotherapy,~\supercite{van2024improving,wolchok2022long} it remains the deadliest form of skin cancer. In contrast, patients with early-stage melanoma have an excellent prognosis,~\supercite{gershenwald2017melanoma} underscoring the importance of timely and accurate diagnosis and treatment. As dermatological assessment is often insufficiently conclusive to make a definitive diagnosis and treatment recommendation for cutaneous melanocytic lesions,~\supercite{chen2025skin} histopathological examination of these lesions after surgical removal is the diagnostic standard.

On histology, melanocytic skin lesions consist of pigment-producing cells called melanocytes. According to the 5\textsuperscript{th} edition of the World Health Organization (WHO) Classification of Skin Tumours,~\supercite{who2023} melanocytic lesions can be classified into nine pathways based on the amount and duration of sun exposure involved in the development, clinical context, anatomical site, histological features, and genetic driver alterations. Each pathway has up to four progression steps, ranging from benign (nevus), to low- and high-grade intermediate (melanocytoma), to malignant (melanoma). Most melanocytic lesions are common nevi, which can often be confidently diagnosed by microscopic examination of hematoxylin and eosin (H\&E)-stained tissue cross-sections alone. However, differentiating between certain pathways or progression steps can be challenging. Some rarer subtypes are easily misclassified because of their atypical appearance, especially by pathologists who might be less familiar with these lesions. Even among experienced dermato\-pathologists, multiple studies report low-to-moderate inter- and intra-observer agreement for specific subtypes.~\supercite{gerami2014histomorphologic, elmore2017pathologists,haggenmuller2025discordance} Immunohistochemical (IHC) staining and molecular analysis can aid diagnosis for ambiguous melanocytic lesions, but they are expensive and can prolong the turnaround time by days to weeks.~\supercite{davis2019current, benton2021impact} Moreover, access to these diagnostic tests is often limited outside of specialized centers, and referring cases for molecular analysis or expert consultation is not feasible everywhere.

Artificial intelligence (AI) for histopathology image analysis has rapidly advanced in recent years. With the ongoing transition to fully digital pathology departments,~\supercite{stathonikos2013going} integrating AI can optimize workflows and support pathologists in their diagnostic tasks.~\supercite{van2021deep} To date, AI models for histopatho\-logical classification of cutaneous melanocytic lesions have primarily been developed for distinguishing nevi from melanomas.~\supercite{van2020segmentation, hohn2021combining, ba2021diagnostic, li2023deep, haggenmuller2024federated, wies2024evaluating, maher2024weakly} Despite the strong discriminative performance demonstrated in many of these studies, their narrow coverage of melanocytic subtypes, particularly the absence of intermediate lesions, limits clinical applicability. A few other studies have instead focused on differentiating Spitz lesions from common nevi and conventional melanomas.~\supercite{snyder2022histologic, hart2019classification, lucassen2026artificial} Classification across the full spectrum of melanocytic subtypes has been investigated only by Yao\textit{~et~al.},~\supercite{yao2026melan} who presented an AI-based retrieval framework built upon a database of region-of-interest images and corresponding information as text. However, their evaluation of the classification performance at whole slide image (WSI) level was similarly limited to distinguishing nevi from melanomas. 

The most recent of these AI models follow the current computational pathology paradigm, in which features are extracted from WSI tiles using foundation models pretrained with self-supervised learning on large-scale pan-cancer datasets, followed by training a small classification model on the resulting feature sets.~\supercite{song2023artificial} While the representational performance of pan-cancer foundation models has continued to improve, model size has grown accordingly, from tens of millions~\supercite{wang2022transformer, chen2022scaling} to more than a billion trainable parameters,~\supercite{scalbert2026abstract, zimmermann2024virchow2} and the computational demands of feature extraction have grown substantially as a consequence. This raises the question of whether billion-parameter pan-cancer foundation models are necessary for AI applications intended for routine clinical practice, or whether comparable performance can be achieved with more efficient alternatives, such as smaller models distilled from them or models pretrained exclusively on data from the target domain.

In this study, we investigate AI-based prediction of the subtype and diagnostic category of melanocytic skin lesions from H\&E-stained WSIs by comparing multiple state-of-the-art foundation models, pretraining a domain-specific feature extractor, and distilling the best-performing foundation model into smaller, more efficient models (Fig.~\ref{fig:overview}). Classification models are trained at the specimen level on the extracted feature sets using a multi-label configuration, predicting an independent probability for each subtype or category. Unlike a single-label approach, this allows the models to represent combined lesions or multiple distinct lesions within the same specimen, and to assign high probabilities to several plausible diagnoses when histological features are ambiguous, analogous to a pathologist's differential diagnosis. The models are developed and internally evaluated on a retrospectively collected dataset of more than 33,000 specimens comprising nearly 69,000 WSIs, which is the largest and most diverse cutaneous melanocytic lesion dataset to date, and externally evaluated on 468 specimens from two centers to assess generalizability across staining and acquisition settings. To determine whether a feature extractor developed for a single pathology domain can compete with pan-cancer foundation models, we pretrain one exclusively on cutaneous melanocytic lesions using DINOv2,~\supercite{oquab2023dinov2} and find that it approaches or matches the performance of state-of-the-art models. Since the computational cost of training and using large foundation models can hinder clinical deployment, we apply knowledge distillation~\supercite{hinton2015distilling} to obtain more efficient variants of the best-performing foundation model, achieving downstream classification performance close to the original model with less than 2\% of the original parameters and 43 times faster feature extraction. In clinical practice, AI models for classifying cutaneous melanocytic lesions could support triaging of complex or urgent cases,~\supercite{ianni2020tailored, lucassen2025artificial} recommending ancillary diagnostic tests,~\supercite{campanella2025real,lucassen2026artificial} and second opinions for pathologists. We explore the first of these applications in a simulation experiment, in which model predictions are used to prioritize specimens in a pathologist's worklist.

\section*{Results}
\subsection*{Dataset statistics}
\begin{figure}[H]
    \centering
    \includegraphics[width=0.9\linewidth]{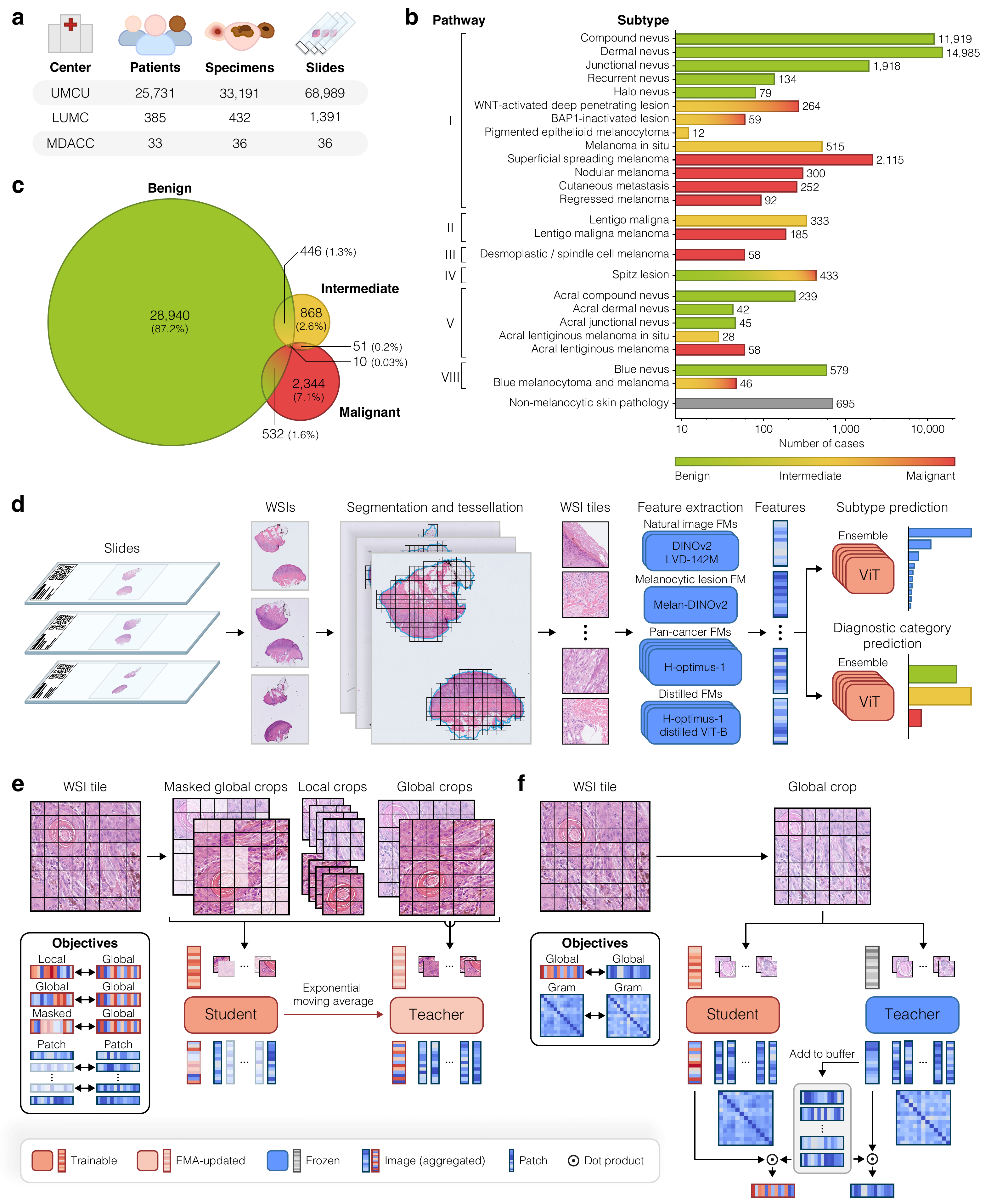}
    \caption{\textbf{Overview of the datasets and AI model development for cutaneous melanocytic lesion classification.} \textbf{a}, Summary of the datasets in terms of the number of patients, specimens, and slides per center. Data from the UMCU were used for AI model development and internal evaluation. Data from the LUMC and MDACC were used for external evaluation. \textbf{b}, Distribution of melanocytic lesion subtypes in the UMCU dataset. Pathway VI and IX in the WHO guidelines represent melanocytic lesions that originate in the mucosa and uvea instead of the skin and, therefore, fell outside of the scope of this study. Congenital nevi from pathway VII were assigned to the common nevi subtypes of pathway I, as the congenital origin is for most lesions not known with certainty. The remaining six pathways are covered by the defined subtypes. The colors denote the diagnostic categories. Subtypes spanning multiple categories are shown with a color gradient. The counts represent the number of specimens with the assigned subtype. Some specimens have multiple assigned subtypes. Note that the horizontal axis scales logarithmically. \textbf{c}, Distribution of the diagnostic categories of melanocytic lesions in the UMCU dataset. \textbf{d}, Each specimen, usually consisting of multiple slides, was digitized to obtain WSIs. Tissue regions were segmented in each image to guide the tessellation, resulting in one set of tiles for the entire specimen. All tiles were converted to feature vectors using several (pathology) foundation models (FMs). Based on these feature sets, classification models (i.e., ensembles of 5 instances based on different random seeds) for melanocytic lesion subtype and diagnostic category prediction were trained. \textbf{e}, A cutaneous melanocytic lesion-specific feature encoder model was trained using the DINOv2 self-supervised learning framework. \textbf{f}, Smaller variants of the H-optimus-1 foundation model were trained using student-teacher knowledge distillation.}
    \label{fig:overview}
\end{figure}

A retrospectively collected dataset from the University Medical Center Utrecht (UMCU), Utrecht, the Netherlands, was used for development and internal evaluation of the classification models. After curation, the dataset consisted of 33,191 tissue specimens of cutaneous melanocytic lesions acquired from 25,731 patients (Fig.~\ref{fig:overview}a). A total of 68,989 H\&E-stained WSIs were collected for these specimens, which occupied 36.0 terabytes of image data. After segmentation and tessellation of the tissue regions on the WSIs, the median number of tiles per specimen was 5,186 (interquartile range, 2,613--11,246; range, 72--1,054,977) at a tile size of 224$\,\times\,$224 pixels using 20$\times$ magnification. The median patient age at the time of presentation was 38 (interquartile range, 28--52; range, 0--100) and 58.2\% were female. Based on the 5\textsuperscript{th} edition of the WHO Classification of Skin Tumours,~\supercite{who2023} we defined a total of 24 melanocytic lesion subtypes and three diagnostic categories (benign, intermediate, and malignant) for classification. The distribution of diagnosed subtypes and diagnostic categories is shown in Fig.~\ref{fig:overview}b~and~\ref{fig:overview}c, respectively, and corresponding patient and lesion characteristics are reported in Extended Data Fig.~\ref{fig:patient_statistics_umcu}. Some subtypes represent lesions grouped across multiple progression steps when the number of specimens was too small for individual subtypes (e.g., WNT-activated deep penetrating lesions, BAP1-inactivated lesions, and blue lesions) or when the specific progression step was known to be challenging to predict from histology (e.g., Spitz lesions).~\supercite{lucassen2026artificial} Of the included specimens, 27,595 (83.1\%) concerned common nevi (i.e., compound, dermal, and junctional nevi). This class imbalance is representative of clinical practice. The most prevalent subtype of melanoma was the superficial spreading type with 2,115 (6.4\%) lesions, comprising both definitive diagnosis of superficial spreading melanoma and lesions with superficial spreading melanoma in the differential diagnosis. The rarest melanocytic subtype included in the dataset was the pigmented epithelioid melanocytoma with only 12 (0.04\%) diagnosed lesions. In total, 1,231 (3.7\%) specimens were assigned more than a single melanocytic subtype (851 combined lesions, 349 differential diagnoses, and 101 specimens with multiple distinct lesions, with some specimens in more than one group). Moreover, in 695 (2.1\%) specimens, a non-melanocytic skin pathology (e.g., basal cell carcinoma) was identified in addition to the melanocytic lesion, which was also included as a separate class for prediction. The dataset was split on a patient level with stratification based on subtype into a training, validation, and internal evaluation set of 70\% (23,038 specimens), 10\% (3,404 specimens), and 20\% (6,749 specimens) of the patients, respectively. External evaluation was performed using a dataset of 432 specimens from the Leiden University Medical Center (LUMC), Leiden, the Netherlands, and a dataset of 36 specimens from the University of Texas MD Anderson Cancer Center (MDACC), Houston, TX, USA (Fig.~\ref{fig:overview}a). The distribution of diagnosed subtypes and diagnostic categories, as well as the corresponding patient and lesion characteristics, are reported in Supplementary Figs.~\ref{fig:case_counts_LUMC_MDACC}, \ref{fig:patient_statistics_LUMC}, and \ref{fig:patient_statistics_MDACC}.

\newpage
\newpage

\subsection*{Subtype prediction}
Classification performance across the melanocytic lesion subtypes was primarily assessed using the macro-averaged F\textsubscript{1}-score (Fig.~\ref{fig:subtyping}b) and top-1, top-2, and top-3 accuracy (Fig.~\ref{fig:subtyping}c). Bootstrapping was used to calculate 95\% confidence intervals (CIs) using the percentile method ($R$ = 10,000 samples). We evaluated classification models developed based on the features of two foundation models pretrained on natural images as baselines (i.e., ImageNet-21K and DINOv2 LVD-142M), our cutaneous melanocytic lesion-specific feature extractor (i.e., Melan-DINOv2), four pan-cancer pathology foundation models (i.e., CONCHv1.5, UNI2-h, Virchow2, and H-optimus-1), and three foundation models distilled from H-optimus-1. A summary of the foundation models with respect to parameter size, architecture, and pretraining dataset is shown in Fig.~\ref{fig:subtyping}a.

Across all evaluation datasets and metrics, the pathology foundation models outperformed the baseline models pretrained on natural images. On the UMCU evaluation set, H-optimus-1 features yielded the highest macro-averaged F$_1$-score of 0.59 (95\% CI, 0.55--0.62) and the highest top-3 accuracy of 0.982 (95\% CI, 0.979--0.985), although differences between the pathology foundation models were relatively small. For the subset of specimens with lesions other than common nevi ($n$ = 1,251), the top-3 accuracy equaled 0.921 (95\% CI, 0.907--0.934). H-optimus-1 also performed best on the external LUMC dataset, with a macro-averaged F$_1$-score of 0.45 (95\% CI, 0.40--0.49) and a top-3 accuracy of 0.88 (95\% CI, 0.85--0.91), closely followed by CONCHv1.5. On the external MDACC dataset, by contrast, UNI2-h achieved the best performance with a macro-averaged F$_1$-score of 0.58 (95\% CI, 0.48--0.65) and a top-3 accuracy of 0.92 (95\% CI, 0.81--1.00). The wide CIs on this dataset reflect its smaller sample size. The cutaneous melanocytic lesion-specific feature encoder performed comparably to the pan-cancer foundation models on the UMCU evaluation set and LUMC dataset but did not outperform the best-performing ones. Within each dataset, model rankings were largely consistent across metrics, whereas rankings differed considerably between datasets. Differences between models were generally smaller in terms of accuracy than macro-averaged F$_1$-score, which can be attributed to the class imbalance. Moreover, the gain from top-2 to top-3 accuracy is larger on the external datasets than on the internal evaluation set. Absolute performance should not be compared directly between the three centers, as dataset size and subtype prevalence differ substantially. Results for all models are reported in Supplementary Tables~\ref{tab:subtype_prediction_UMCU},~\ref{tab:subtype_prediction_LUMC}, and~\ref{tab:subtype_prediction_MDACC}.

Per-subtype performance on the UMCU evaluation set based on H-optimus-1 features is shown in Fig.~\ref{fig:subtyping}d. Reported as F$_1$-score and the number of lesions in the training set ($n$), performance was highest for blue nevi (0.94; $n$ = 401), dermal nevi (0.84; $n$ = 10,308), and Spitz lesions (0.82; $n$ = 295), and lowest for acral dermal nevi (0.29; $n$ = 27), acral lentiginous melanomas in situ (0.25; $n$ = 18), and pigmented epithelioid melanocytomas (0.00; $n$ = 8). No single foundation model performed best for all subtypes (Extended Data Fig.~\ref{fig:heatmap_UMCU}). Across the subtypes, F$_1$-scores showed a moderate positive correlation with the log-transformed number of lesions in the training set (Pearson's $r$ = 0.61 [$P$ = 0.001], Spearman's $\rho$ = 0.58 [$P$ = 0.003], Fig.~\ref{fig:subtyping}h). Rare subtypes were also represented by few lesions in the evaluation set, so their F$_1$-scores carry more uncertainty. False-positive and false-negative predictions for the UMCU evaluation set can be seen in the multi-label confusion matrix in Extended Data Fig.~\ref{fig:confusion_UMCU}. Most of the errors (approximately three quarters of the false positives and false negatives) were correctly predicted as common nevi, but received the incorrect subtype (i.e., compound, dermal, or junctional). When combining these subtypes, the F$_{1}$-score for common nevi equals 0.96. Predictions exactly matched the ground truth in 4,937 out of 6,356 specimens (77.7\%) with a single subtype, compared with 106 out of 393 specimens (27.0\%) with multiple assigned subtypes. Among these specimens, a considerable proportion (22.6\%) involved missed non-melanocytic skin pathologies. Multi-label confusion matrices for the LUMC and MDACC datasets are provided in Supplementary Figs.~\ref{fig:confusion_LUMC} and \ref{fig:confusion_MDACC}, respectively.

Representative example specimens, including subtype-specific attention maps and the classification results, are shown in Fig.~\ref{fig:subtyping_attn}. Each attention map reflects the relative weight assigned by the model to individual tiles when forming the specimen-level prediction. To obtain a separate attention map for each subtype, we modified the network architecture of the classification model (see Methods), at a slight cost in performance (macro-averaged F$_1$-score of 0.57 [95\% CI, 0.53--0.60] versus 0.59 [95\% CI, 0.55--0.62] for the original architecture using H-optimus-1 features on the UMCU evaluation set). Tiles with the highest attention scores were predominantly located within the cutaneous melanocytic lesions. In some specimens, the attention maps highlighted different areas of the lesion specific to the associated subtype. For example, in Fig.~\ref{fig:subtyping_attn}e, the more heavily pigmented region received high attention in the map for WNT-activated deep penetrating lesions, whereas the remainder of the lesion was highlighted in the map for dermal nevi. In other specimens, however, the attention maps for different subtypes highlighted largely the same region. In Fig.~\ref{fig:subtyping_attn}a, for instance, both the superficial spreading melanoma and the pre-existing dermal nevus were correctly predicted, yet the attention maps for both subtypes focused on the melanoma component. Moreover, high attention was typically concentrated on a subset of the lesional tiles rather than spread across the entire lesion, even in specimens with a single predicted subtype (Fig.~\ref{fig:subtyping_attn}f), and occasionally included the dermis (Fig.~\ref{fig:subtyping_attn}b,c).

\subsection*{Knowledge distillation}
Although H-optimus-1 achieved the best performance on both the internal UMCU evaluation set and the external LUMC dataset, it is also the largest model and therefore requires the most computational resources for feature extraction and, by extension, clinical deployment. We investigated to what extent the representational performance of H-optimus-1 for cutaneous melanocytic lesion assessment can be transferred to smaller, computationally cheaper models. To this end, we applied knowledge distillation, a technique in which a smaller student model is trained to reproduce the outputs of a larger teacher model (Fig.~\ref{fig:overview}f). We trained three student Vision Transformer (ViT)~\supercite{dosovitskiy2020vit} models of decreasing size, ViT-Base (85.7 million parameters), ViT-Small (21.6 million parameters), and ViT-Tiny (5.5 million parameters), to match the local and global feature representations of H-optimus-1 (1.13 billion parameters).

\begin{figure}[H]
    \centering
    \includegraphics[width=\linewidth]{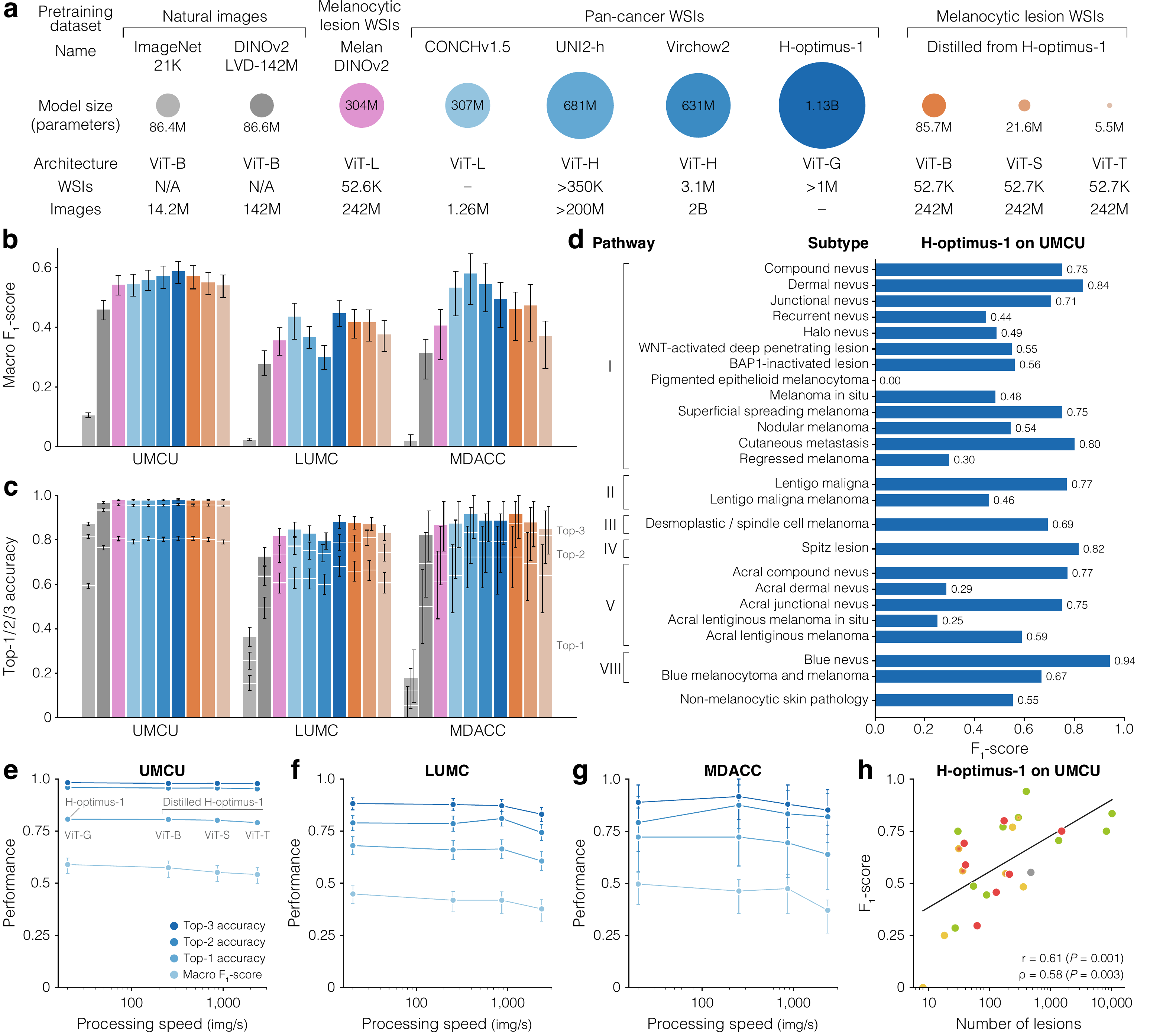}
    \caption{\textbf{Cutaneous melanocytic lesion subtype prediction performance.} \textbf{a}, Summary of the evaluated foundation models for feature extraction, covering the model size, architecture, and pretraining data. The benchmark included two foundation models trained on natural images as a baseline, our cutaneous melanocytic lesion-specific feature encoder (i.e., Melan-DINOv2), four pan-cancer pathology foundation models (i.e., CONCHv1.5, UNI2-h, Virchow2, and H-optimus-1), and three distilled variants of H-optimus-1. K, thousand; M, million; B, billion. \textbf{b},\textbf{c}, Predictive performance of classification models based on the extracted feature sets across the UMCU evaluation set ($n$ = 6,749 specimens), the LUMC dataset ($n$ = 432 specimens; 23/25 classes), and the MDACC dataset ($n$ = 36 specimens; 15/25 classes), measured in terms of the macro-averaged F$_1$-score (\textbf{b}) and top-1/2/3 accuracy (\textbf{c}). Error bars represent 95\% CIs. \textbf{d}, Predictive performance per subtype on the UMCU evaluation set using features extracted with H-optimus-1 measured in terms of the F$_1$-score. \textbf{e--g}, Predictive performance of classification models using features extracted with H-optimus-1 and its distilled variants plotted against the processing speed in images per second on the UMCU evaluation set (\textbf{e}), the LUMC dataset (\textbf{f}), and the MDACC dataset (\textbf{g}). Inference time represents the average of 20 consecutive measurements after 5 non-recorded warmup runs using a single 16\,GB NVIDIA V100 GPU and a batch size of 256. Error bars represent 95\% CIs. \textbf{h}, F$_1$-score on the UMCU evaluation set based on features extracted using H-optimus-1 plotted against the log-transformed number of lesions in the training dataset per subtype shows a moderate correlation (Pearson's $r$ = 0.61 [$P$ = 0.001] and Spearman's $\rho$ = 0.58 [$P$ = 0.003]). Colors represent the diagnostic category of the subtypes and match with Fig.~\ref{fig:overview}b. Note that the horizontal axis scales logarithmically.}
    \label{fig:subtyping}
\end{figure}

On the UMCU evaluation set (Fig.~\ref{fig:subtyping}e), the difference in macro-averaged F$_1$-score between ViT-Base distilled from H-optimus-1 and the original model was -0.02 (95\% CI, -0.04 to 0.01), at a 12.5$\times$ reduction in inference time. For the distilled ViT-Small and ViT-Tiny models, the differences were -0.04 (95\% CI, -0.07 to -0.01) and -0.05 (95\% CI, -0.08 to -0.02), at 43.1$\times$ and 117.9$\times$ reductions in inference time, respectively. Top-3 accuracy decreased slightly for all three distilled models, from 0.982 for H-optimus-1 to at least 0.978. On the LUMC and MDACC datasets (Fig.~\ref{fig:subtyping}f), the ViT-Base and ViT-Small models closely matched the performance of H-optimus-1, with a larger drop seen for the ViT-Tiny model. Some point estimates of the performance of the distilled models are higher than for the original H-optimus-1 model.

\subsection*{Addition of clinical information for prediction}
In addition to the histological appearance, pathologists often rely on clinical information, such as the age of the patient at presentation, the sex, and the anatomical site of the melanocytic lesion on the skin, to make a (differential) diagnosis. We investigated whether providing these clinical variables as input to the classification models, in combination with the features extracted from the WSIs, could improve the predictive performance. 

Our results show that only the classification model based on features extracted with the ImageNet-21K foundation model, which performed worst on the subtype prediction task, benefited from additional clinical information (Extended Data Fig.~\ref{fig:clinical_diff}a). The macro-averaged F$_1$-score improved from 0.105 (95\% CI, 0.096--0.113) to 0.157 (95\% CI, 0.141--0.171), with the largest gains seen for the acral compound nevus (0.31) and acral lentiginous melanoma (0.29) subtypes, characterized by the localization on the palms of the hands and soles of the feet (Extended Data Fig.~\ref{fig:patient_statistics_umcu}c), as well as lentigo maligna (0.16) and lentigo maligna melanoma (0.16) subtypes, typically seen on the head of older patients (Extended Data Fig.~\ref{fig:patient_statistics_umcu}a,c). In comparison, a logistic regression model fitted only on these clinical variables achieved a macro-averaged F$_1$-score of 0.123 (95\% CI, 0.110--0.133). On the other hand, combining clinical variables with WSI features extracted using any of the other nine foundation models did not improve the performance aggregated across subtypes on the UMCU evaluation set (Extended Data Fig.~\ref{fig:clinical_diff}b). While the F$_1$-score showed slight improvements for some of the same subtypes mentioned above, other categories showed a slight degradation in performance. Results for all classification models combining WSI features and clinical information are reported in Supplementary Tables~\ref{tab:subtype_prediction_UMCU_clinical}, \ref{tab:subtype_prediction_LUMC_clinical}, and~\ref{tab:subtype_prediction_MDACC_clinical}, as well as \ref{tab:diagnostic_category_UMCU_clinical}, \ref{tab:diagnostic_category_LUMC_clinical}, and~\ref{tab:diagnostic_category_MDACC_clinical}.

\newpage

\newpage

\begin{figure}[H]
    \centering
    \includegraphics[width=\linewidth]{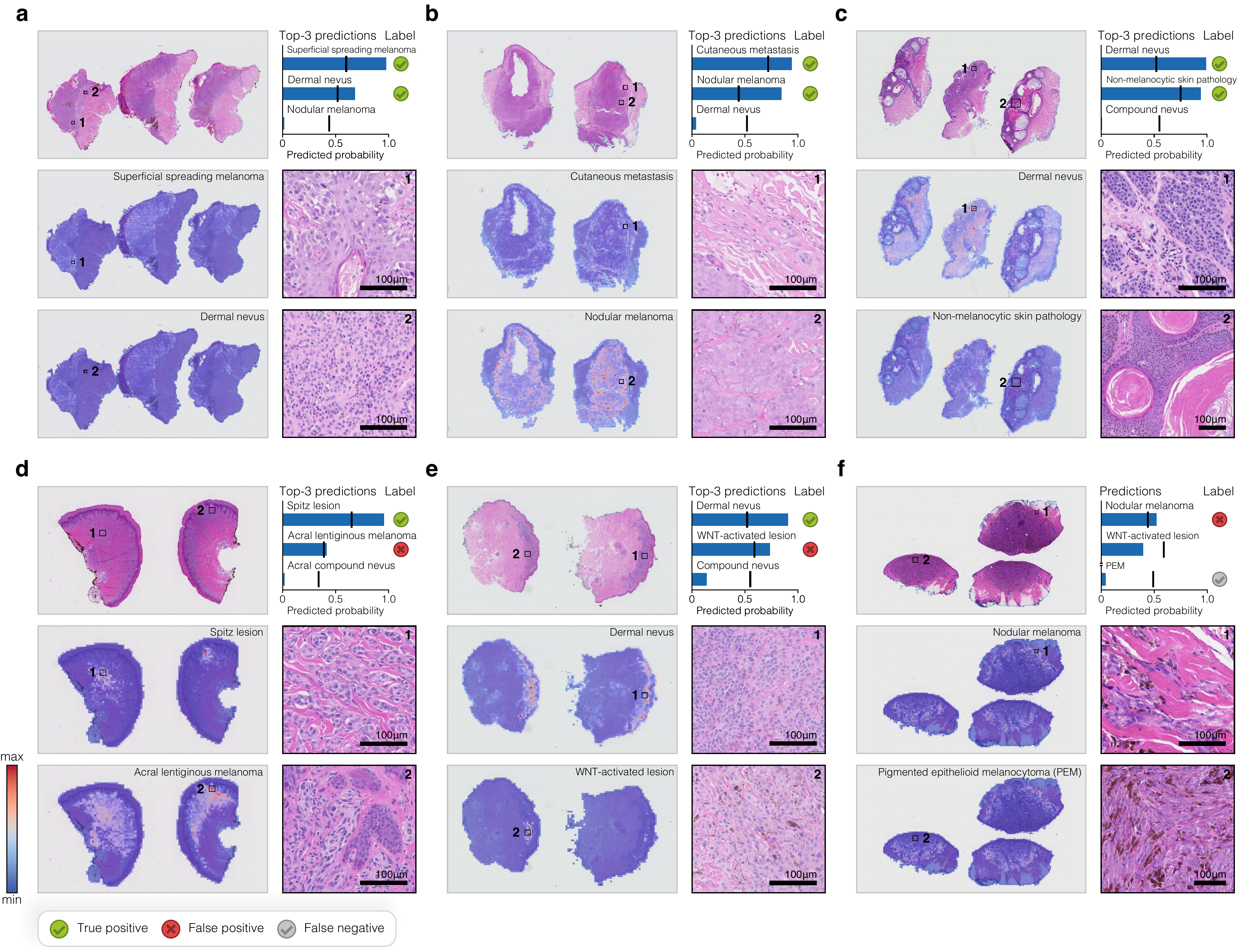}
    \caption{\textbf{Qualitative evaluation of subtype predictions.} Three examples of correctly classified specimens in the top row (\textbf{a--c}) and partially correct or incorrect classifications in the bottom row (\textbf{d--f}). For each example specimen, the top left image shows a representative part from one of the WSIs. The top right chart indicates the predicted probability for the top-3 subtypes (unless otherwise specified) and the ground truth label, with the threshold per subtype indicated by vertical black bars. Two attention maps for the most relevant subtypes are shown in the middle and bottom left images. Attention scores were normalized per specimen. The middle and bottom right images display two regions at a higher magnification, which either coincide with high attention scores or are relevant to the associated subtype. The patterns in the selected examples were generally seen across multiple lesions of the same subtype. Predicted probabilities and attention maps were obtained from a single instance of the classification model (1 out of 5 in the ensemble) based on features extracted using H-optimus-1. To obtain a separate attention map for each subtype, we modified the network architecture of the classification model (see Methods). \textbf{a}, A correctly predicted superficial spreading melanoma and dermal nevus, concerning a melanoma originating from a pre-existing nevus. \textbf{b}, A correctly predicted differential diagnosis between a nodular melanoma and a cutaneous melanoma metastasis. \textbf{c}, A correctly predicted dermal nevus and non-melanocytic skin pathology, concerning a combined nevus and seborrheic keratosis. \textbf{d}, A predicted differential diagnosis of a Spitz lesion (correct) and an acral lentiginous melanoma (incorrect). \textbf{e}, A correctly predicted dermal nevus with a more heavily pigmented area, which was misclassified as a WNT-activated deep penetrating lesion component. \textbf{f}, A pigmented epithelioid melanocytoma (PEM), which was incorrectly predicted to be a nodular melanoma. The predicted probability for PEM was ranked fourth out of all subtypes.}
    \label{fig:subtyping_attn}
\end{figure}
\newpage

\subsection*{Diagnostic category prediction}
Classification performance for the diagnostic categories of melanocytic lesions was primarily assessed using the macro-averaged F\textsubscript{1}-score (Fig.~\ref{fig:diagnostic_category_results}a) and accuracy (Fig.~\ref{fig:diagnostic_category_results}b). Some lesions which were grouped together in the subtyping experiment (e.g., Spitz lesions) were divided over different categories for this task. We evaluated the same foundation models as for the subtype prediction task (Fig.~\ref{fig:subtyping}a).

The pathology foundation models showed comparable and consistent performance across the evaluation datasets and metrics. Features extracted with H-optimus-1 again resulted in the best performance, with a macro-averaged F$_1$-score of 0.80 (95\% CI, 0.78--0.82) and an accuracy of 0.931 (95\% CI, 0.925--0.937) on the UMCU evaluation set. H-optimus-1 also performed best on the external LUMC dataset, with a macro-averaged F$_1$-score of 0.77 (95\% CI, 0.73--0.81) and an accuracy of 0.76 (95\% CI, 0.72--0.80), and on the external MDACC dataset, with a macro-averaged F$_1$-score of 0.81 (95\% CI, 0.63--0.93) and an accuracy of 0.83 (95\% CI, 0.69--0.94). Results for all models are reported in Supplementary Tables~\ref{tab:diagnostic_category_UMCU},~\ref{tab:diagnostic_category_LUMC}, and~\ref{tab:diagnostic_category_MDACC}. 

Multi-label confusion matrices showing the classification predictions based on H-optimus-1 features on the UMCU evaluation set, LUMC dataset, and MDACC dataset are provided in Fig.~\ref{fig:diagnostic_category_results}c, d, and e, respectively. The F$_1$-score on the UMCU evaluation set was best for benign lesions (0.98), followed by malignant lesions (0.81), and then intermediate lesions (0.60). Subtypes for which the predicted diagnostic categories showed the least exact agreement with the ground truth mainly included pigmented epithelioid melanocytomas (33.3\%), Spitz lesions (38.2\%), and BAP1-inactivated lesions (40.0\%), as well as acral lentiginous melanomas in situ (16.7\%), regressed melanomas (30.0\%), and melanomas in situ (51.0\%), for which IHC staining and molecular testing often play an important role in diagnosis. Most of the malignant lesions incorrectly predicted to be benign were superficial spreading melanomas. The predictive performance for the intermediate category was also lowest for the LUMC and MDACC datasets. Representative example specimens, including diagnostic category-specific attention maps and the classification results, are shown in Extended Data Fig.~\ref{fig:diagnostic_categor_attn_maps}.

\subsection*{AI-guided prioritization of pathology worklists}
\begin{figure}[H]
    \centering
    \includegraphics[width=\linewidth]{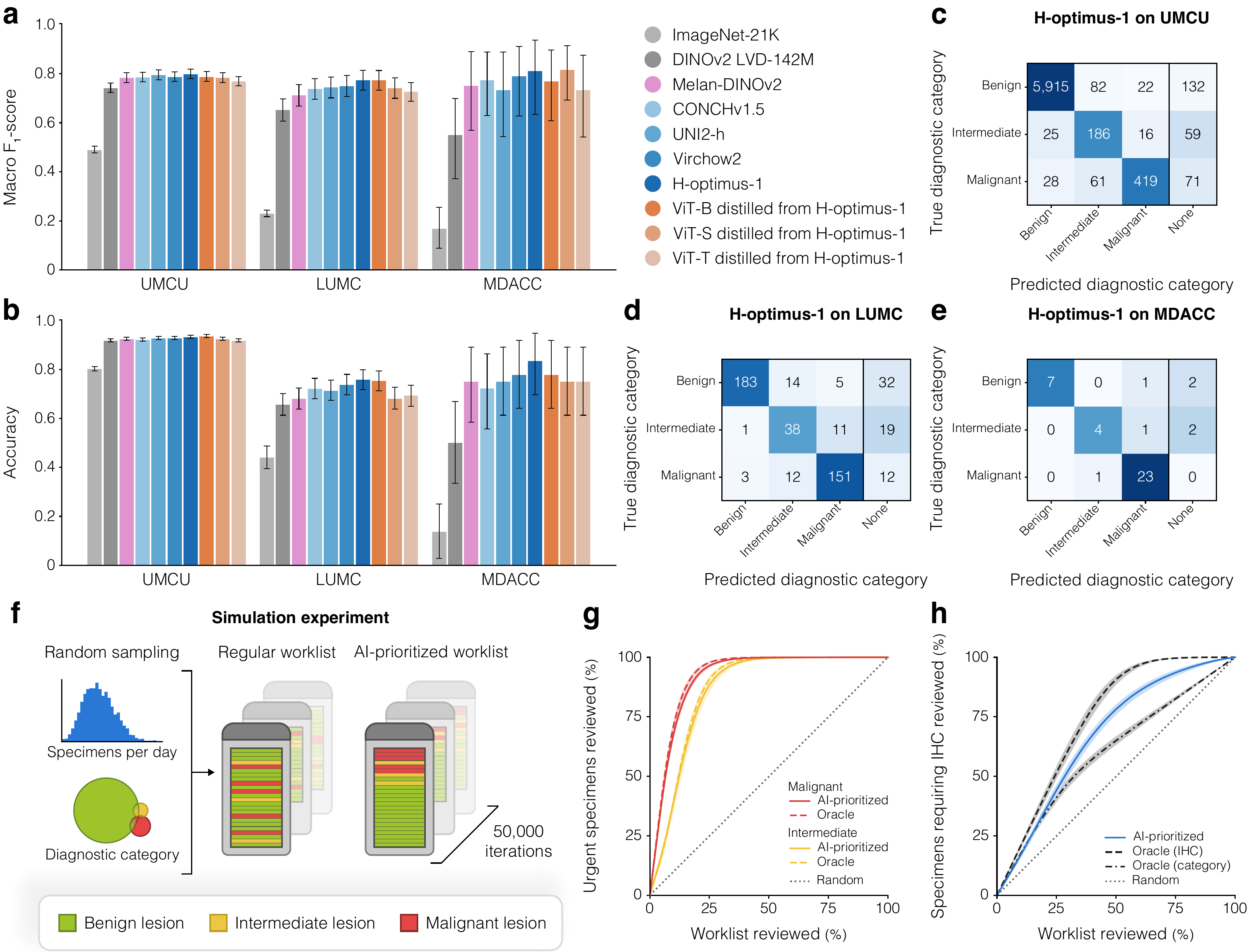}
    \caption{\textbf{Cutaneous melanocytic lesion diagnostic category prediction performance.} \textbf{a}, \textbf{b}, Predictive performance of classification models based on the extracted feature sets across the UMCU evaluation set ($n$ = 6,749 specimens), the LUMC dataset ($n$ = 432 specimens), and the MDACC dataset ($n$ = 36 specimens), measured in terms of the macro-averaged F$_1$-score (\textbf{a}) and accuracy (\textbf{b}). A summary of the foundation models can be found in Fig.~\ref{fig:subtyping}a. Error bars represent 95\% CIs. \textbf{c--e}, Multi-label confusion matrices showing the classification predictions based on H-optimus-1 features on the UMCU evaluation set (\textbf{c}), the LUMC dataset (\textbf{d}), and the MDACC dataset (\textbf{e}). \textbf{f}, AI-guided prioritization of specimens was studied in a simulation experiment. For a total of 50,000 iterations, specimens were randomly sampled with replacement from the UMCU evaluation set, comparing randomly ordered worklists with worklists ordered by a severity score derived from the predicted diagnostic category probabilities. \textbf{g}, Simulated percentage of specimens with malignant and intermediate lesions reviewed against the percentage of specimens on the worklist reviewed. Oracle lines illustrate the theoretical best possible performance. Shaded areas represent 95\% CIs. \textbf{h}, Simulated percentage of specimens for which at least one IHC stain was requested against the percentage of specimens on the worklist reviewed for the subset of the UMCU evaluation set accessioned between 2021 and 2023 ($n$ = 1,460 specimens). Oracle (category) and oracle (IHC) lines illustrate the theoretical best possible performance when ordering based on the diagnostic category (with random ordering among specimens with lesions of the same category) and IHC use, respectively. Shaded areas represent 95\% CIs.}
    \label{fig:diagnostic_category_results}
\end{figure}

To assess how AI-based prediction of diagnostic categories could affect the pathology workflow, we simulated daily worklists with prioritization of specimens based on the UMCU evaluation set (Fig.~\ref{fig:diagnostic_category_results}f). Predictions from the classification model trained on features extracted with H-optimus-1 were used in the simulation. A single severity score was calculated by accumulating the predicted probability for the intermediate and malignant category, the latter multiplied by a factor of two. The order was determined by ranking specimens on the worklist from high to low based on the severity score. Randomly ordered worklists were used as baseline for comparison, which reflects current clinical practice in most pathology departments, as the diagnostic category is typically not known in advance. Additionally, we assessed how AI-based prioritization using the same approach could affect requests for IHC staining. This simulation was performed on the subset of specimens from the UMCU evaluation set accessioned between 2021 and 2023, as IHC usage substantially increased over time, with the data from the last years being most representative of current clinical practice at the UMCU. 

In simulated daily worklists, AI-based prioritization allowed 96.2\% (95\% CI, 95.7--96.9) of malignant and 87.0\% (95\% CI, 85.8--89.2) of intermediate cutaneous melanocytic lesions to be examined within the first quarter of the worklist (Fig.~\ref{fig:diagnostic_category_results}g), compared with 25\% for a randomly ordered worklist. The best possible (i.e., oracle) performance after a quarter of the worklist equaled 97.7\% (95\% CI, 97.5--98.2) and 90.0\% (95\% CI, 88.8--91.7) for malignant and intermediate lesions, respectively, meaning that AI-based prioritization realized 97.9\% and 95.4\% of the gain of perfect ordering. The performance of the classification model predictions and subsequent severity score on the complete UMCU evaluation set yielded a concordance index of 0.988 (95\% CI, 0.986--0.990). 

IHC staining was requested as part of diagnostic practice for 701 out of the 1,460 specimens (48.0\%) accessioned between 2021 and 2023. Subdivided per diagnostic category, IHC staining was used considerably more for intermediate and malignant lesions, equal to 96.1\% and 85.3\%, respectively, compared to 33.4\% of benign lesions. Using the same severity score as before, AI-based prioritization allowed 78.4\% (95\% CI, 76.0--80.0) of the specimens requiring IHC to be examined within the first half of the worklist (Fig.~\ref{fig:diagnostic_category_results}h), compared with 50\% for randomly ordered worklists. For comparison, a perfect ordering by true diagnostic category reached 65.0\% (95\% CI, 63.3--66.7), and a perfect ordering by IHC use reached 90.7\% (95\% CI, 88.6--92.3). This translates to 69.8\% of the gain of perfect ordering by IHC realized. AI-based prioritization outperformed the category-based oracle because the latter orders specimens randomly within each category, whereas the continuous severity score also ranked specimens within categories. The performance on the complete UMCU evaluation set yielded a concordance index (in this case equivalent to the area under the receiver operating characteristic curve) of 0.858 (95\% CI, 0.835--0.878).

\vspace{1cm}

\newpage

\section*{Discussion}
As the incidence of cutaneous melanoma continues to rise,~\supercite{siegel2025cancer, IKNLdata} pathologists are facing a growing caseload of melanocytic lesions requiring examination. With the aim of supporting pathologists in routine diagnostic practice, we developed AI models for predicting the subtype and diagnostic category of cutaneous melanocytic lesions from routine H\&E-stained WSIs, which were trained and evaluated on the largest and most diverse cutaneous melanocytic lesion dataset to date. We compared state-of-the-art foundation models for feature extraction, pretrained a melanocytic lesion-specific feature extractor that approached or matched their performance, and improved foundation model efficiency through knowledge distillation. Using a simulation experiment, we demonstrated the potential of AI-based worklist ordering for prioritizing malignant and intermediate lesions, as well as specimens requiring IHC staining, which could lead to faster diagnosis and treatment.

The classification models presented in this study were developed and evaluated on more than 33,000 cutaneous melanocytic lesions from the pathology department of the UMCU, the largest national referral center for ambiguous melanocytic lesions in the Netherlands.~\supercite{ebbelaar2026expert} As a result, many uncommon and extremely rare subtypes were included in the dataset alongside the common ones. Over the last decade, our understanding of the biology of melanocytic lesions has grown considerably, driven largely by molecular analyses that reveal the underlying genetic alterations, and the diagnostic guidelines have evolved accordingly. To reflect these advances, a subset of lesions was re-examined and, where appropriate, their diagnoses were updated to align with the current WHO Classification of Skin Tumours.~\supercite{who2023} 
Whereas previous AI models were largely limited to distinguishing nevi from melanomas,~\supercite{van2020segmentation, hohn2021combining, ba2021diagnostic, li2023deep, haggenmuller2024federated, wies2024evaluating, maher2024weakly} we included lesions from the entire spectrum of melanocytic lesions to better reflect routine diagnostic practice and, therefore, expect these models for subtype and diagnostic category prediction to translate better to the clinic.

The best classification performance was achieved using features extracted with H-optimus-1 (Fig.~\ref{fig:subtyping}b,c). On the UMCU evaluation set, the subtype prediction model reached a macro-averaged F$_1$-score of 0.59 and a top-3 accuracy of 0.982, while the diagnostic category was predicted with an F$_1$-score of 0.80 and an accuracy of 0.931. The models also generalized to the external datasets from the LUMC and MDACC, although absolute performance cannot be compared directly between datasets because the prevalence of subtypes and diagnostic categories differs substantially. Across all datasets, the pathology foundation models achieved broadly comparable performance, outperforming the baseline foundation models pretrained on natural images. The feature extraction model pretrained specifically on melanocytic lesions performed close to, or on par with, the state-of-the-art pathology foundation models, but did not outperform the best model on any dataset. Because the foundation models differ in training data, model size, and pretraining method, we cannot attribute these performance differences to any single factor. Nevertheless, the cellular appearance of cutaneous melanocytic lesions varies considerably, and some appearances occur only rarely. We hypothesize, therefore, that pretraining on a pan-cancer dataset, which exposes the model to a wider range of histological morphologies and acquisition settings, may benefit feature extraction in this pathology domain and generalization to other centers. Zooming in on the classification performance per subtype, it becomes apparent that no single foundation model performed best for every subtype (Extended Data Fig.~\ref{fig:heatmap_UMCU}). Hence, ensembling of classification models trained on features from different foundation models might improve the classification performance further, although this comes at a large computational cost. We demonstrated a moderate positive correlation ($r$ = 0.61; $\rho$ = 0.58; Fig.~\ref{fig:subtyping}h) between performance and log-transformed number of lesions in the training set for each subtype on the UMCU evaluation set. Improving the classification performance and reducing the evaluation uncertainty for the rarest subtypes, such as pigmented epithelioid melanocytomas ($n$ = 12) and acral lentiginous melanomas in situ ($n$ = 28), will likely require international collaboration to collect many specimens.

For a subset of lesions, in particular diagnostically challenging ones, the diagnosis relies not only on histomorphological features visible on H\&E-stained WSIs, but also on IHC expression patterns and findings from molecular testing. For example, melanocytic markers such as SOX10 are frequently used to assess invasion, especially in areas with dense inflammatory infiltrate where it can be difficult to identify melanocytes on H\&E-stained cross-sections. These markers can, therefore, be decisive in distinguishing melanoma in situ from superficial spreading melanoma, which was one of the most relevant failure modes of our model (Extended Data Fig.~\ref{fig:confusion_UMCU}). This suggests there might be an upper bound on the classification performance for some subtypes achievable by AI models limited to H\&E-stained WSIs. Most subtype misclassifications occurred among compound, dermal, and junctional nevi. Some of these errors likely reflect label noise rather than model errors, as common nevi are typically examined less thoroughly than other subtypes, a single nest of melanocytes in the epidermis or dermis can alter the diagnosis, and the distinction between these subtypes has no therapeutic consequences. Of greater clinical concern is the small number of malignant lesions that the subtype and diagnostic category models predicted as benign. In this study, classification thresholds were optimized for the highest macro-averaged F$_1$-score. However, for applications such as triaging, thresholds could be adjusted to favor recall for malignant lesions at the expense of precision. Classification of non-melanocytic skin pathologies was also challenging, likely because this class comprised a heterogeneous mix of neoplastic and inflammatory conditions, and only non-melanocytic pathologies co-occurring with melanocytic lesions were included. Training on a larger number of isolated non-melanocytic skin diseases could improve performance for this class. Nonetheless, including this category is an important strength of our approach, since a model restricted to melanocytic lesions would inevitably overlook or mistake co-occurring pathologies in such specimens. 

Distilling the feature representation capability of H-optimus-1 into smaller ViT models with between 13 and 205 times fewer parameters substantially reduced the inference time, while classification models trained on the extracted feature sets performed on par with, or close to, those based on the original model for the subtype prediction task (Fig.~\ref{fig:subtyping}e--g). This is in line with findings from other recent work on knowledge distillation for pathology foundation models.~\supercite{filiot2025distilling,grashei2026pathryoshka} Our results show a trade-off between efficiency and classification performance. In our opinion, the best trade-off was achieved by the ViT-Small model distilled from H-optimus-1, which showed a decrease of 0.04 in F$_1$-score and 0.003 in top-3 accuracy on the UMCU evaluation set compared to the original model, a drop that is acceptable for most practical purposes. At the same time, it used less than 2\% of the model parameters and 25\% of the feature dimensionality, and inference was around 43 times faster. Smaller models with fewer parameters enable inference on more widely available hardware,  reduce the inference time per image, and produce lower-dimensional feature vectors that take up less storage space and speed up downstream computation.

The spatial relationship between histopathological features can be essential for differentiating certain subtypes. For example, the distinction between superficial spreading and nodular melanoma depends on whether the epidermal component extends more than three rete ridges beyond the dermal component.~\supercite{who2023} The absence of positional information for the features during training might account for part of the misclassifications between these and other subtypes, although incorporating positional encodings did not improve overall classification performance in preliminary experiments. Spatial information can also be relevant when multiple subtypes are predicted for a single specimen. While multi-label prediction enables the models to account for differential diagnoses, combined lesions, and multiple distinct lesions, how the predicted subtypes are related is currently not predicted. For example, the concurrent prediction of superficial spreading melanoma and dermal nevus may indicate either a melanoma arising in a pre-existing nevus, which is typically located beneath or adjacent to the melanoma, or two separate lesions coincidentally present in the same specimen. Attention maps per subtype, as we explored in this study, could provide a means of localization. However, while the attention maps highlighted the regions associated with the predicted subtype in some specimens (Fig.~\ref{fig:subtyping_attn}e), high-attention regions in other specimens did not clearly coincide with the associated subtype despite a correct prediction (Fig.~\ref{fig:subtyping_attn}a,c). Finally, incorporating clinical variables such as age at presentation, sex, and anatomical site did not improve the overall performance of the best-performing models, despite these variables being strongly associated with certain subtypes and used by pathologists for diagnosis. This may partly be because some clinical variables can be inferred from the WSIs, such as an acral anatomical site from a hyperkeratotic stratum corneum or the approximate patient age from the degree of solar elastosis in sun-exposed skin.

We included top-3 accuracy as one of the main evaluation metrics because it reflects how the subtype prediction model could be used in clinical practice as a second-opinion tool. In this setting, the model would present pathologists with a shortlist of the three most probable subtypes for each specimen. On the UMCU evaluation set, this list contained the diagnosed subtype(s) for 98.2\% of all specimens and for 92.1\% of the specimens with lesions other than common nevi. This could be especially valuable for rare subtypes that general pathologists or pathologists working in smaller laboratories seldom encounter, prompting them to consider diagnoses they might otherwise overlook or to request ancillary testing or expert consultation. Another way in which clinical benefit could be achieved, in this case from predicting the diagnostic category, is through worklist ordering. By prioritizing malignant and intermediate lesions over benign ones, pathologists can examine these specimens first and request ancillary tests, such as IHC staining and molecular analysis, or external consultation sooner, potentially leading to earlier definitive diagnosis and treatment. Moreover, examining these typically more challenging lesions at the start of the day might also reduce the risk of diagnostic errors by mitigating fatigue.~\supercite{reiner2012insidious} We investigated the effect of AI-guided prioritization of specimens by simulating 50,000 worklists from the UMCU evaluation set. In these simulations, 96.2\% of malignant and 87.0\% of intermediate melanocytic lesions were examined within the first quarter of the worklist (Fig.~\ref{fig:diagnostic_category_results}g), compared with 25\% for a randomly ordered worklist. In addition, AI-based prioritization allowed 78.4\% of the specimens requiring IHC to be examined within the first half of the worklist (Fig.~\ref{fig:diagnostic_category_results}h), where this would only be 50\% for randomly ordered worklists. Day-of-week and seasonal variation, as well as the batched arrival of specimens from different sources (e.g., dermatology departments or general practices), are likely to affect the melanocytic lesion distribution in clinical practice, but for simplicity were not considered in the simulation. Furthermore, specimens with non-melanocytic skin pathologies, which form a large part of the routine caseload, were not included in the simulated worklists, although the same prioritization principle is applicable to all dermatopathology specimens. The downstream effect on the turnaround time was not modeled, as this strongly depends on how processes in the pathology laboratory are configured. Next steps towards clinical implementation include extending the approach to non-melanocytic skin pathologies and evaluating AI-based worklist ordering prospectively to validate the simulation results.

By covering a broad spectrum of cutaneous melanocytic lesions, using multi-label prediction to capture the full complexity of real-world specimens, and reducing computational cost through knowledge distillation, our AI models are designed to support diagnostic decision-making in routine pathology practice. We also accounted for co-occurring non-melanocytic skin pathologies and simulated the potential effect of AI-based worklist ordering, hoping to encourage others to consider the practical requirements for clinical deployment from the outset. As the incidence of cutaneous melanoma continues to rise, efficient AI models such as those presented here could help pathology departments manage growing caseloads, prioritize urgent and challenging specimens, and bring diagnostic support otherwise mainly available in specialized centers.

\section*{Methods}
\subsection*{Study design}
This multicenter study was performed using retrospectively collected data from the pathology departments at the University Medical Center Utrecht (UMCU), Utrecht, the Netherlands, the Leiden University Medical Center (LUMC), Leiden, the Netherlands, and the University of Texas MD Anderson Cancer Center (MDACC), Houston, TX, USA. Data from the UMCU were used for AI model development and internal evaluation. External evaluation was performed using data from the LUMC and MDACC. The study does not fall within the scope of the Dutch Medical Research Involving Human Subjects Act (WMO) and therefore does not require approval from an accredited medical ethics committee in the Netherlands. Nevertheless, an independent quality assessment (25U-0162) was conducted at the UMCU to ensure compliance with relevant laws and regulations, including those related to the informed consent procedure, data management, privacy, and legal considerations. All data were de-identified. Data from patients who had opted out of the use of their data for research purposes were excluded.

\subsection*{Dataset curation}
\subsubsection*{Internal}
All pathology reports accessioned between January 1, 2013, and August 31, 2023, with any melanocytic lesion PALGA~\supercite{casparie2007pathology} code attached were queried from a database at the pathology department of the UMCU. This query resulted in the retrieval of 35,246 reports with associated clinical information. The pathology reports were manually checked and divided into a separate report for every specimen in case multiple specimens were originally grouped together in a single report. The tissue specimens consisted of shave and punch biopsies, excisions, and amputated digits. Complete excisions after an initial biopsy or excision were only included if sufficient tumor tissue remained for diagnosis. Specimens with non-melanocytic skin pathologies (e.g., folliculitis, verruca vulgaris, basal cell carcinoma) were only included in the combined presence of a melanocytic lesion. Non-cutaneous melanocytic lesions (e.g., mucosal melanoma, uveal melanoma, extracutaneous metastasis) were excluded. A flowchart of the specimen selection process is shown in Extended Data Fig.~\ref{fig:flow_chart}.

The extracted pathology reports were written shortly after the time of accession as part of routine clinical practice by general pathologists and more specialized dermatopathologists. Whereas the earliest specimens were diagnosed exclusively based on H\&E-stained slides, in more recent years, IHC staining and molecular testing were increasingly used for diagnosis. The diagnosis for each specimen was manually retrieved from the pathology report. Given the evolution of diagnostic guidelines for melanocytic lesions over the past decade,~\supercite{elder20202018, barnhill2023revision, duncan2026shifts} two pathologists experienced in dermatopathology (G.B. and W.B.) reviewed a combined total of 3,315 specimens. Where appropriate, diagnoses were updated to align with the 5\textsuperscript{th} edition of the WHO Classification of Skin Tumours.~\supercite{who2023} Melanocytic lesions for which a definitive diagnosis could not be rendered based on the information available were either assigned multiple diagnostic labels to reflect the differential diagnosis, or were excluded. Specimens with combined lesions (e.g., a superficial spreading melanoma with a pre-existing nevus) or multiple distinct lesions were also assigned more than one diagnostic label. For each specimen, all unique formalin-fixed, paraffin-embedded tissue slides of sufficient scanning quality were collected from the digital archive. WSI acquisition was performed using a ScanScope XT scanner (Aperio, Vista, CA, USA) at 20$\times$ magnification with a resolution of 0.50 \textmu m per pixel (slides scanned before 2016), a NanoZoomer 2.0-XR scanner (Hamamatsu Photonics, Hamamatsu, Shizuoka, Japan) at 40$\times$ magnification with a resolution of 0.23 \textmu m per pixel (slides scanned starting from 2016 until May 2022), and a NanoZoomer S360 scanner (Hamamatsu Photonics, Hamamatsu, Shizuoka, Japan) at 40$\times$ magnification with a resolution of 0.23 \textmu m per pixel (slides scanned after May 2022).

The curated dataset from the UMCU consisted of 68,989 H\&E-stained WSIs across 33,191 specimens, collected from 25,731 patients, and occupies 36.0 terabytes of image data. The dataset was split on a patient level with stratification based on subtype into a development set for training (70\%) and validation (10\%), as well as an independent evaluation set (20\%) to assess the classification performance.

\subsubsection*{External}
Specimens for the external datasets were purposively selected to capture a broad diversity of melanocytic lesion subtypes, subject to availability at the external center, and reviewed before model evaluation to ensure diagnostic consistency with the UMCU dataset. These sets served to assess the models' generalizability across centers and should not be interpreted as representative of real-world prevalence. The LUMC dataset comprised 432 specimens from 385 patients, accessioned between January 1, 2020, and December 31, 2024. For each specimen, all H\&E-stained WSIs were collected, amounting to a total of 1,391. WSIs were acquired using the Philips Ultra Fast scanner (Philips, Best, the Netherlands) at 40× magnification with a resolution of 0.25 \textmu m per pixel. 
The MDACC dataset comprised 36 specimens from 33 patients, accessioned between January 1, 2012, and December 31, 2025, with a single representative WSI per specimen.  WSI acquisition was performed using an Aperio GT450 scanner (Leica Biosystems, Deer Park, IL, USA) at 40× magnification with a resolution of 0.26 \textmu m per pixel.

\subsection*{Preprocessing and feature extraction}
Tissue cross-sections and pen markings were segmented in each WSI at 1.25$\times$ magnification using SlideSegmenter.~\supercite{lucassen2024tissue} The resulting tissue segmentation maps were used to guide the WSI tessellation. Non-overlapping tiles were extracted from the WSIs at 20$\times$ magnification. Tiles with pen markings or without tissue were excluded. As a baseline, feature vectors were extracted for all tiles using two feature encoders developed on natural images: (1) ViT-Base pretrained on ImageNet-21K and finetuned on ImageNet-1K~\supercite{dosovitskiy2020vit} producing 768-dimensional feature vectors for tiles of 224$\,\times\,$224 pixels, and
(2) ViT-Base pretrained on LVD-142M using DINOv2~\supercite{oquab2023dinov2} producing 768-dimensional feature vectors for tiles of 224$\,\times\,$224 pixels. In addition, feature vectors were extracted using four publicly available  state-of-the-art pathology foundation models:
(1) CONCHv1.5~\supercite{ding2025multimodal} producing 768-dimensional feature vectors for tiles of 512$\,\times\,$512 pixels,
(2) UNI2-h~\supercite{chen2024uni} producing 1,536-dimensional feature vectors for tiles of 224$\,\times\,$224 pixels,
(3) Virchow2~\supercite{zimmermann2024virchow2} producing 2,560-dimensional feature vectors for tiles of 224$\,\times\,$224 pixels, and
(4) H-optimus-1~\supercite{scalbert2026abstract} producing 1,536-dimensional feature vectors for tiles of 224$\,\times\,$224 pixels. A comparison of the model and training dataset sizes is shown in Fig.~\ref{fig:subtyping}a.

\subsection*{Self-supervised pretraining}
In addition to the publicly available foundation models for feature extraction, we pretrained a ViT-Large model only on cutaneous melanocytic lesion WSIs using DINOv2~\supercite{oquab2023dinov2} (Fig.~\ref{fig:overview}e). This self-supervised learning method combines the student-teacher knowledge distillation approaches of DINO~\supercite{caron2021emerging} and iBOT.~\supercite{zhou2021ibot} In DINO, the student model is mainly trained using local crops to match the probability distributions predicted by the teacher model based on global crops from augmented variants of the same image. The student and teacher share the same ViT architecture and multilayer perceptron (MLP) projection head, yet the student's parameters are learned by minimizing the cross-entropy loss between their predicted distributions through gradient descent, whereas the teacher's parameters are an exponential moving average of the student's parameters over previous iterations. In iBOT, the student is instead trained using global crops with masked patches to match the probability distributions predicted by the teacher based on unmasked global crops from the same image with a different augmentation, as well as predicting the distributions for the individual masked patches based on the remaining contextual information from the same augmented crop. To encourage a uniform span of features within a batch, KoLeo regularization~\supercite{sablayrolles2018spreading} is used in DINOv2. We used the original teacher softmax-centering instead of Sinkhorn-Knopp batch normalization~\supercite{caron2020unsupervised} and a shared MLP projection head for the training objectives.

The pretraining dataset consisted of the 23,038 specimens from the training set, as well as the 1,250 specimens excluded for classification model development and evaluation during the data curation process (Extended Data Fig.~\ref{fig:flow_chart}). Although these lesions were either too ambiguous to be assigned a (differential) diagnosis given the available information, or the subtype was too rare for a separate category and could not be logically grouped, their WSIs were suitable to be used for pretraining. None of these excluded specimens originated from patients included in the validation or test sets. This yielded a total of 242 million tissue image tiles of 256$\,\times\,$256 pixels extracted from 52,631 WSIs. Hyperparameter settings mostly followed conventional values for the DINOv2 pretraining procedure and are reported in Supplementary Table~\ref{tab:dinov2_hyperparameters}. The model was pretrained starting from randomly initialized parameters with a batch size of 2,048 for approximately a single epoch without high-resolution finetuning. Tiles from WSIs of rare subtypes were oversampled during training. Image augmentations included random resized cropping (2 global crops and 8 local crops), horizontal flipping, color jittering, grayscale conversion, Gaussian blurring, and solarization, similar to the original DINOv2 augmentation strategy. The teacher model parameters were used for feature extraction, producing 1,024-dimensional feature vectors for tiles of 224$\,\times\,$224 pixels.

\subsection*{Knowledge distillation}
Compact student models (i.e., ViT-Base, ViT-Small, ViT-Tiny) were trained using knowledge distillation to match the probability distributions predicted by H-optimus-1 as a frozen teacher model. The distillation method we used shares key principles with the self-distillation approach of DINOv2, as both methods are self-supervised (i.e., trained without labels) and combine objectives at a global (crop) and local (patch) level, but differs with respect to the training objectives. A single augmented image crop is provided to the student and teacher, both producing a pooled global feature embedding and a grid of local patch embeddings. Global teacher embeddings are stored in a queue of 8,192 entries that serves as a bank of non-parametric prototypes. Following SEED,\supercite{fang2021seed} rather than matching embeddings directly, the cosine similarities between the global teacher and student embedding and all queue entries are computed, the teacher's similarities are converted by a temperature-scaled softmax into a probability distribution, and the student is trained to minimize the Kullback-Leibler (KL) divergence from this distribution. For local features, the relational structure among patches is distilled for each image by computing Gram matrices using teacher and student, converting each row to a probability distribution using a temperature-scaled softmax, and training the student to minimize the KL divergence to the teacher. For both objectives, a separate projection head is attached to the student model to map the representation to the dimensionality of the features of the teacher.

The distillation dataset was the same as the self-supervised pretraining dataset. Hyperparameter settings for the distillation procedure are reported in Supplementary Table~\ref{tab:knowledge_distillation_hyperparameters}. The student model was trained from randomly initialized parameters with a batch size of 512 until the training loss converged, for at most one epoch. Tiles from specimens with lesions of all subtypes other than common nevi were oversampled during training.  Image augmentations included resized cropping, flipping, color jittering, and Gaussian blurring. Additionally, Mixup~\supercite{zhang2017mixup} was applied to blend each image with a randomly paired one in the batch, generating support points outside the original image manifold.~\supercite{beyer2022knowledge} The three student models were used for feature extraction: (1) ViT-Base producing 768-dimensional feature vectors for tiles of 224$\,\times\,$224 pixels, (2) ViT-Small producing 384-dimensional feature vectors for tiles of 224$\,\times\,$224 pixels, and (3) ViT-Tiny producing 192-dimensional feature vectors for tiles of 224$\,\times\,$224 pixels.

\subsection*{Classification model training and inference}
Subtype and diagnostic category prediction were both formulated as multi-label classification tasks. ViT models (depth~=~2, heads~=~4, MLP-ratio~=~4, embedding dimension~=~384) were trained at specimen level (i.e., using tiles from all WSIs belonging to the same specimen grouped together) to predict an independent probability for each class, using sigmoids as the final activation function. Separate models were trained for per-class attention map visualization using a modified ViT architecture, in which classification (CLS) tokens were defined for each class, attention masks were applied between the CLS tokens, and a single attention head was used at the last self-attention layer. Model parameters were optimized by minimizing the binary cross-entropy loss averaged across classes for at most 1,000,000 iterations starting from randomly initialized parameters using the AdamW~\supercite{loshchilov2019decoupled} optimization algorithm ($\beta_1$~=~0.9, $\beta_2$~=~0.999). Only a single specimen was used per iteration, as the number of feature vectors differs between specimens. Gradients were accumulated over every 500 iterations. The learning rate was 0.0005 at the start and halved after every 100,000 iterations. The loss on the validation set was evaluated every 10,000 iterations, and the network parameters that resulted in the smallest validation loss were saved. The model was trained with attention dropout ($p$~=~0.5). In addition, feature vectors were randomly excluded during training to introduce additional variation ($p$~=~0.5). If the total number of features for a specimen exceeded a maximum of 25,000 feature vectors, a subset equal in size to the maximum was randomly selected. This only applied to less than 10\% of specimens at a tile size of 224$\,\times\,$224 pixels. Hyperparameters were tuned based on the predictive performance on the validation set. For each configuration, five model instances were trained using different random seeds, with the same seeds across the experiments. For all models, the final classification layer was replaced by per-class logistic regression models fitted on the final feature embedding, which overall performed slightly better. Classification thresholds were selected by maximizing the macro-averaged F$_1$-score on the validation set. At inference time, probabilities predicted by the five model instances were averaged to obtain model ensemble predictions. For specimens with more than 25,000 feature vectors, inference was repeated 10 times using different randomly selected subsets equal in size to the maximum and predictions were averaged.

\subsection*{Evaluation}
The predictive performance of the classification models was measured using the F$_1$-score (i.e., the harmonic mean of the precision and recall) per class. Scores were aggregated over the classes using micro, macro, and weighted averaging. Evaluation of the subtype prediction performance in terms of the F$_1$-score on the two external datasets was limited to the subset of available subtypes. False-positive and false-negative predictions were visualized in multi-label confusion matrices.~\supercite{heydarian2022mlcm} For the subtype prediction task, the multi-label top-$k$ accuracy was calculated as 
\begin{equation}
   \text{Top-}k\text{ accuracy} = \frac{1}{N} \sum_{i=1}^{N} \frac{|y^{(i)} \cap \hat{y}^{(i)}_k|}{\min(k, |y^{(i)}|)}
\end{equation}
where $N$ is the number of specimens, $y^{(i)}$ is the set of true classes for sample $i$, $\hat{y}^{(i)}_k$ is the set of classes with the top-$k$ largest predicted probability for sample $i$, $|y^{(i)} \cap \hat{y}^{(i)}_k|$ represents the number of true classes found in top-$k$ predictions, and $\min(k, |y^{(i)}|)$ is the number of true classes capped at $k$. For diagnostic category prediction, the accuracy was defined as the proportion of specimens for which all predicted classes exactly match the true classes. Bootstrapped 95\% CIs for each metric were calculated using the percentile method ($R$ = 10,000 samples). The association between the per-subtype F$_{1}$-score and the log-transformed number of lesions in the training set was assessed using Pearson's and Spearman's correlation coefficients, with two-sided $P$ values.

\subsection*{Simulation}
In the simulation experiment, the number of specimens on the worklist per iteration was sampled from the distribution of the daily volume observed in the complete UMCU dataset over the full collection period, excluding days where the number of specimens equaled zero. Specimens were randomly sampled with replacement from the UMCU evaluation set to form the daily worklist. Specimens with multiple diagnostic categories were assigned the most severe category as ground truth label. A single severity score was calculated by accumulating the predicted probability for the intermediate and malignant category, the latter weighted by a factor of two. The order was determined by ranking specimens on the worklist from high to low based on the severity score. Randomly ordered worklists were used as baseline for comparison. The simulation was repeated for 50,000 iterations. Results were plotted as the percentage of specimens with malignant and intermediate lesions examined against the percentage of specimens on the worklist reviewed. The theoretical best possible performance was calculated by ordering the worklist by the ground truth category (i.e., malignant, followed by intermediate, followed by benign) and referred to as the oracle model. The achieved gain was defined as the improvement of the AI-based ordering over the random ordering, expressed as a percentage of the improvement of the oracle model over the random ordering, at a given percentage of the worklist reviewed. For reference, Harrell's concordance index~\supercite{harrell1982evaluating} was additionally calculated on the complete evaluation set. The simulation was repeated on the subset of the UMCU evaluation set of specimens accessioned between 2021 and 2023, focused on IHC staining requests. For this experiment, a second oracle model was included, in which the worklist was ordered by the IHC staining requests themselves. The simulation was repeated for 50,000 daily worklists. To estimate the uncertainty, 95\% CIs were obtained using the percentile method by repeating the complete simulation on $R$ = 10,000 bootstrap resamples of the UMCU evaluation set.

\subsection*{Computing hardware and software}
We used Python (v3.11.14) and PyTorch~\supercite{paszke2019pytorch} (v2.9.0, CUDA 12.8) (\url{https://pytorch.org}) in combination with the open-source models and libraries outlined below for all experiments and analyses in the study. Implementations of the publicly available foundation models were obtained from the HuggingFace Hub (v0.36.0) and can be found at the following links: ViT-Base pretrained on ImageNet-21K (\url{https://huggingface.co/google/vit-base-patch16-224-in21k}), ViT-Base pretrained on LVD-142M using DINOv2 (\url{https://huggingface.co/facebook/dinov2-base}), CONCHv1.5 (\url{https://huggingface.co/MahmoodLab/conchv1\_5}), UNI2-h (\url{https://huggingface.co/MahmoodLab/UNI2-h}), Virchow2 (\url{https://huggingface.co/paige-ai/Virchow2}), and H-optimus-1 (\url{https://huggingface.co/bioptimus/H-optimus-1}). For pretraining the models using self-supervised learning and knowledge distillation, we built upon the LightlyTrain framework (v0.15.1) (\url{https://github.com/lightly-ai/lightly-train}). We implemented a custom dataloader class to enable tile-loading directly from WSIs. For DINOv2 pretraining, we used 2$\,\times\,$8 180\,GB NVIDIA DGX B200 GPU nodes configured for multi-GPU, multi-node training. For knowledge distillation, at most four of these GPUs were used in parallel. Loading of tiles from WSIs was supported by OpenSlide (v3.4.1), openslide-python (v1.4.2), wsidicom (v0.28.1), Pydicom (v3.0.1), and FastSlide (v0.8.0), wrapped inside SlideLoader (\url{https://github.com/RTLucassen/slideloader}) for a unified interface. Tissue segmentation was performed using SlideSegmenter (\url{https://github.com/RTLucassen/slidesegmenter}). We used or built upon the ViT implementation from timm (v1.0.24). All computations for downstream experiments (i.e., feature extraction, classification model training and inference) were performed on fractional NVIDIA DGX B200 GPUs, except for the inference time experiments, which were performed on a single 16\,GB NVIDIA Tesla V100 GPU. We used Scikit-learn~\supercite{pedregosa2011scikit} (v1.9.0) for logistic regression. Scipy (v1.18.0) was used to quantify the correlation. An implementation of the multi-label confusion matrix~\supercite{heydarian2022mlcm} (\url{https://github.com/mrh110/mlcm}) was used in the classification model evaluation. SimpleITK (v2.5.2), Pillow (v11.3.0), Tifffile (v2025.10.16), Scikit-image (v0.25.2), OpenCV-python (v4.12.0.88), and Torchvision (v0.24.0, CUDA 12.8) were used for basic image loading and processing operations. Pandas (v2.3.3) was used for working with tabular data and Matplotlib (v3.10.8) was used to create the initial figures.

\section*{Data availability}
All relevant data supporting the findings of this study are available within the paper and its supplementary material. Raw data that support the findings of this study are not openly available because of patient privacy reasons but can be made available upon reasonable request. Requests for access can be directed to the corresponding author.

\section*{Code availability}
Code for model development and evaluation, as well as the trained model parameters, are available at \url{https://github.com/RTLucassen/melanocytic_lesion_classification}. The parameters of the distilled H-optimus-1 models have not been made publicly available, because the H-optimus-1 license prohibits the distribution of derivative models.

\section*{Acknowledgements}
This research was financially supported by the Hanarth Fonds. The funder played no role in study design, data collection, analysis and interpretation of data, or the writing of this manuscript. The authors gratefully acknowledge the Supercomputing Center at Eindhoven University of Technology for providing access to their SPIKE-1 high-performance computing infrastructure and thank Bas Maat for his technical support.

\section*{Author contributions}
R.L., W.B., and M.V. conceptualized the study. 
R.L., M.R., P.V., G.B., C.T.-C., V.P., A.S., and W.B. participated in data collection, curation, and verification. 
R.L. and M.V. designed the methodology.
R.L. developed the models and performed the evaluation.
R.L., W.B., and M.V. analyzed and interpreted the results.
R.L. wrote the original draft.
W.B. and M.V. supervised the project.
R.L., W.B., and M.V. participated in funding acquisition.
All authors had full access to all the data in the study.
All authors read, edited, and approved the final manuscript.
All authors accept the final responsibility to submit for publication and take responsibility for the contents of the manuscript.

\section*{Competing interests}
The authors declare no competing interests.

\newpage
\printbibliography

\newpage

\renewcommand{\figurename}{Extended Data Figure}
\setcounter{figure}{0}
\renewcommand{\thefigure}{\arabic{figure}}
\renewcommand{\theHfigure}{supp.\arabic{figure}}

\renewcommand{\tablename}{Extended Data Table}
\setcounter{table}{0}
\renewcommand{\thetable}{\arabic{table}}
\renewcommand{\theHtable}{supptab.\arabic{table}}

\section*{Extended Data}

\begin{figure}[H]
    \centering
    \includegraphics[width=\linewidth]{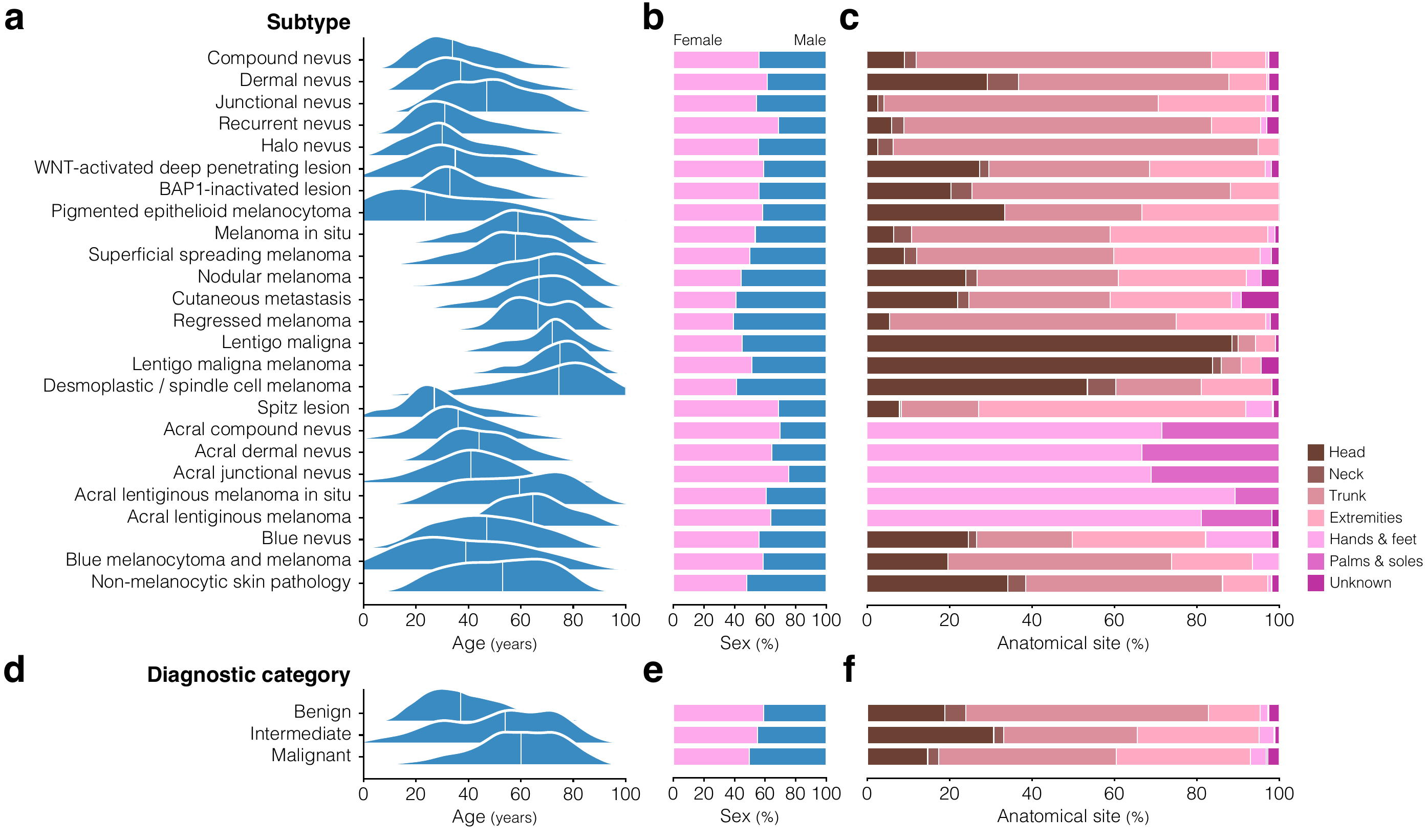}
    \caption{\textbf{Patient characteristics for the UMCU dataset.} \textbf{a--c}, Distribution of patient age at presentation (\textbf{a}), sex (\textbf{b}), and anatomical site (\textbf{c}) stratified per cutaneous melanocytic lesion subtype. \textbf{d--f}, Distribution of patient age at presentation (\textbf{d}), sex (\textbf{e}), and anatomical site (\textbf{f}) stratified per cutaneous melanocytic lesion diagnostic category. Lesions were classified as acral when located on the palms, on the soles, or in the nail unit. Lesions with the hand or foot as the reported anatomical site were classified as acral only if histology showed a thick stratum corneum.}
    \label{fig:patient_statistics_umcu}
\end{figure}

\newpage
\begin{figure}[H]
    \centering
    \includegraphics[width=0.8\linewidth]{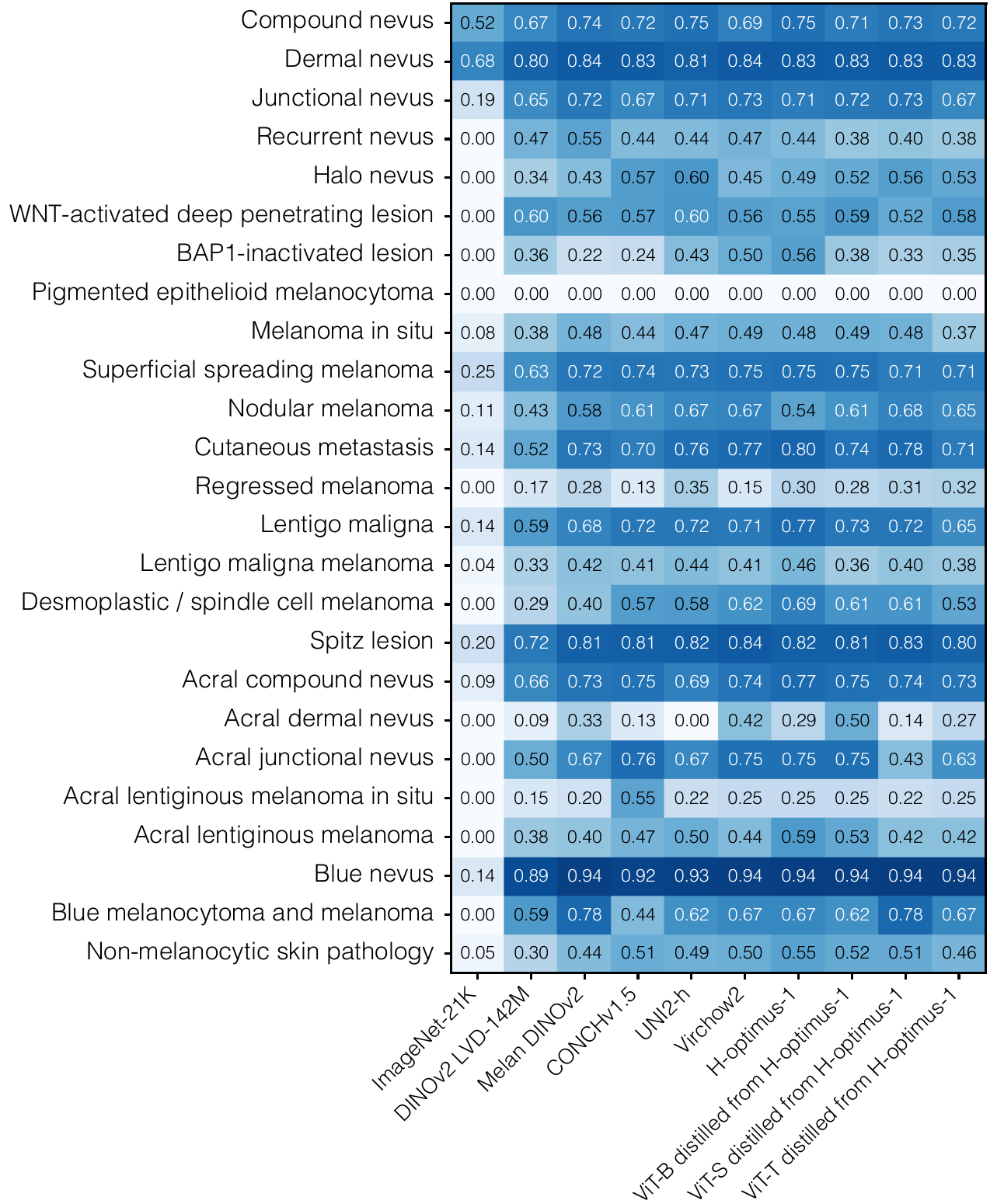}
    \caption{\textbf{Cutaneous melanocytic lesion subtype prediction performance on the UMCU evaluation set.} Heatmap showing the predictive performance across different foundation models measured in terms of the F$_1$-score.}
    \label{fig:heatmap_UMCU}
\end{figure}

\newpage
\begin{figure}[H]
    \centering
    \includegraphics[width=\linewidth]{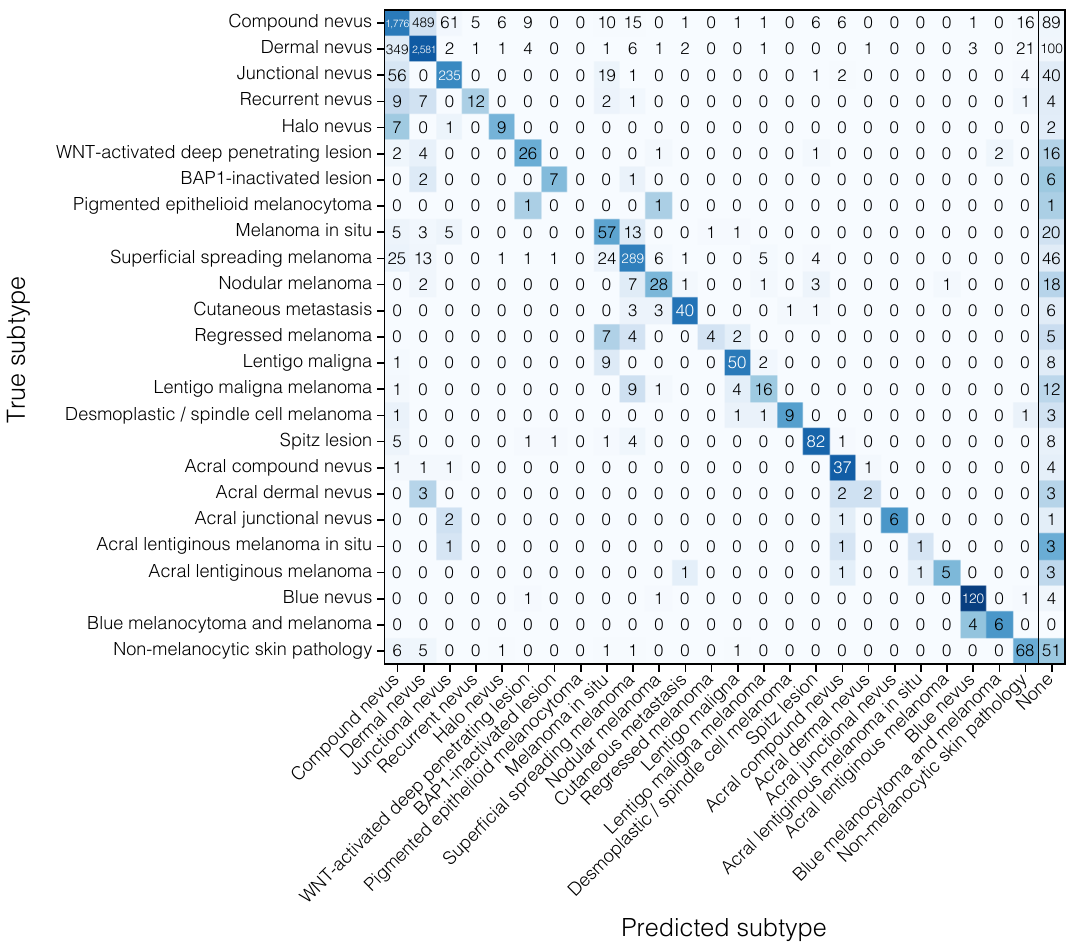}
    \caption{\textbf{Cutaneous melanocytic lesion subtype predictions on the UMCU evaluation set.} Multi-label confusion matrices showing the predictive performance based on features extracted with H-optimus-1.}
    \label{fig:confusion_UMCU}
\end{figure}

\newpage
\begin{figure}[H]
    \centering
    \includegraphics[width=\linewidth]{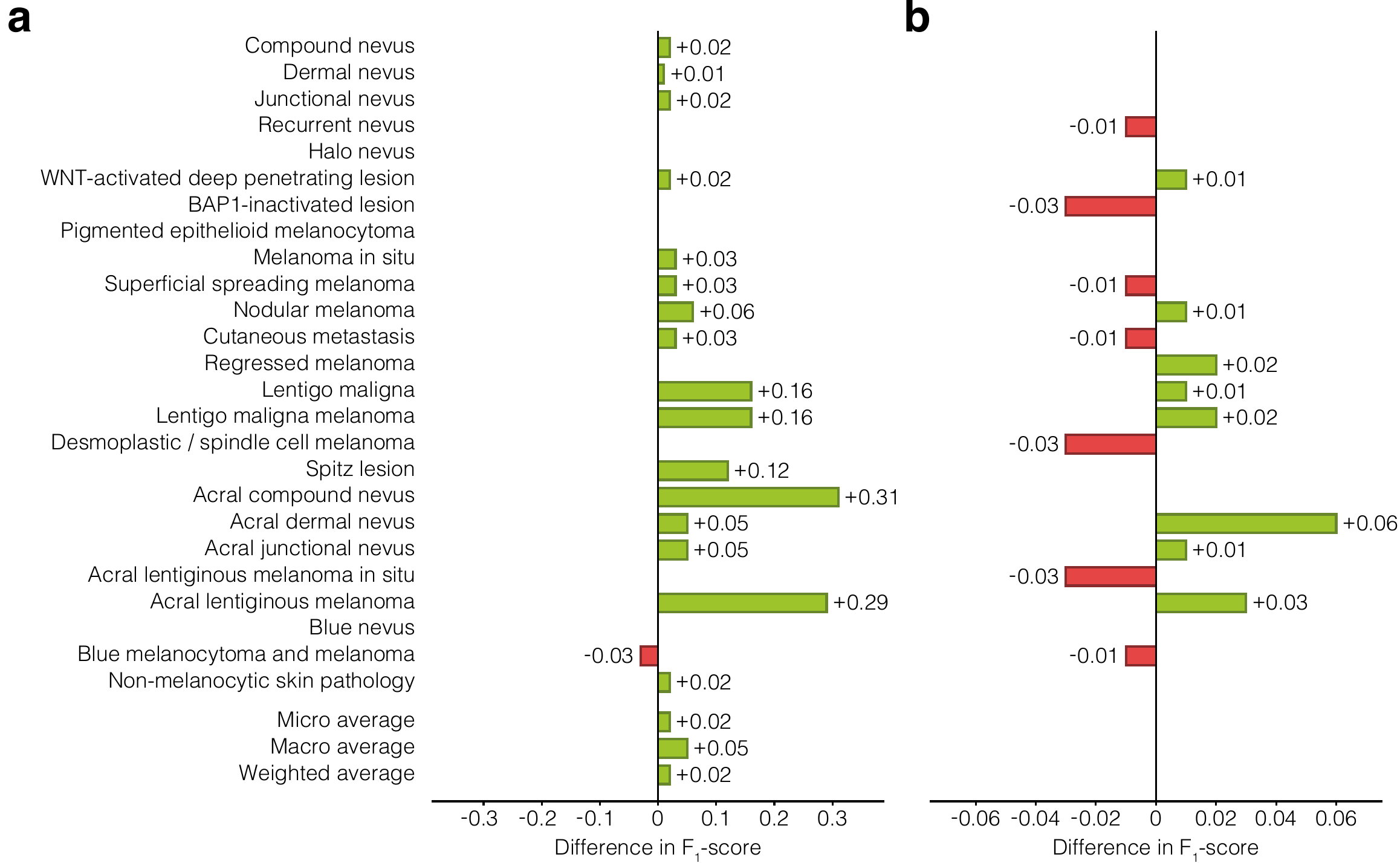}
    \caption{\textbf{Effect of incorporating clinical information on melanocytic lesion subtype prediction performance.} \textbf{a},\textbf{b}, Difference in F$_1$-score per subtype on the UMCU evaluation set using the classification models based on features extracted with the ImageNet-21K pretrained foundation model (\textbf{a}) and the average across the nine other foundation models (\textbf{b}).}
    \label{fig:clinical_diff}
\end{figure}

\begin{figure}[H]
    \centering
    \includegraphics[width=0.95\linewidth]{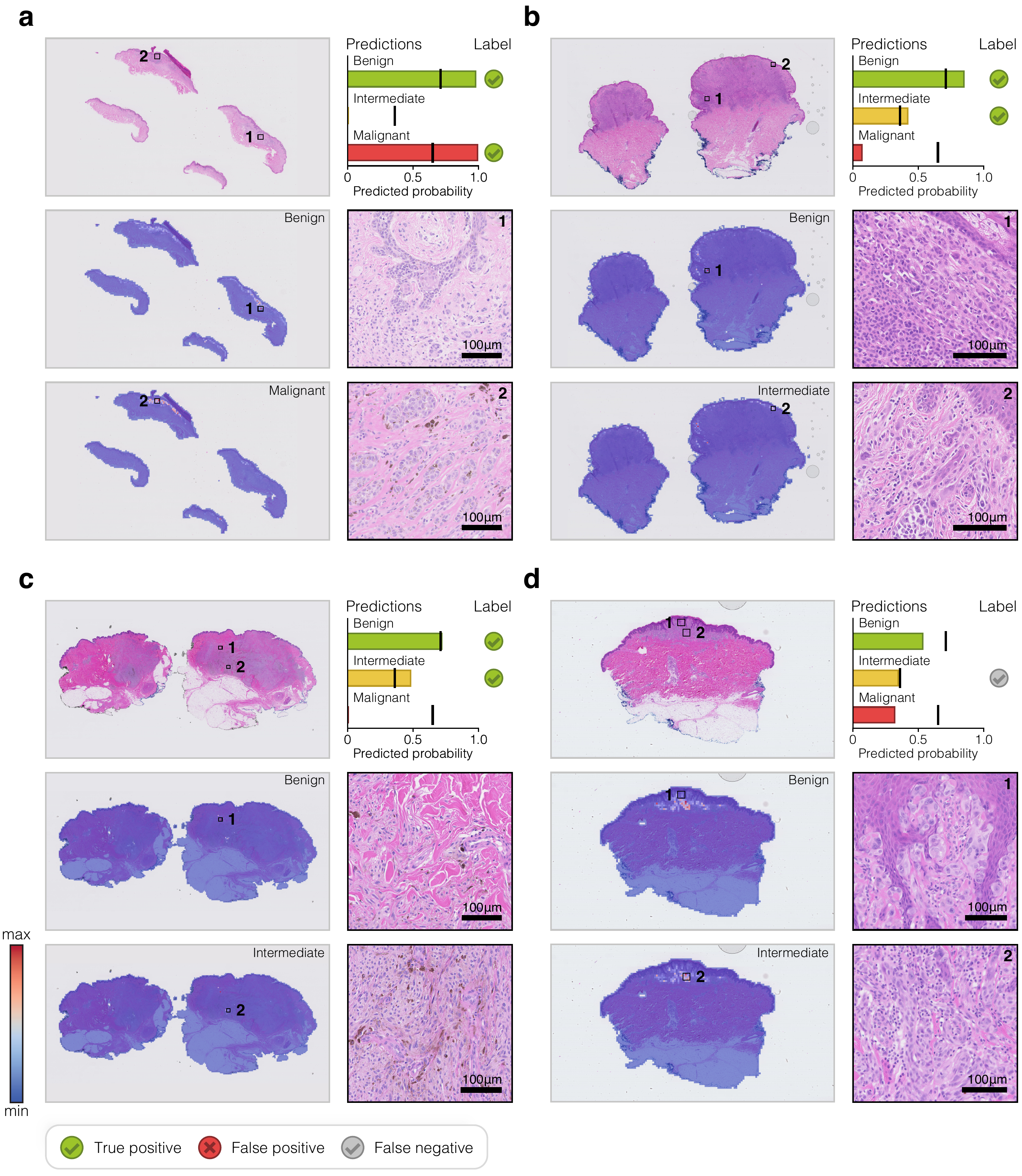}
    \caption{\textbf{Qualitative evaluation of diagnostic category predictions.} For each example specimen, the top left image shows a representative part from one of the WSIs. The top right chart indicates the predicted probability for the diagnostic categories (benign, intermediate, malignant) and the ground truth label, with the threshold per category indicated by vertical black bars. Two attention maps for the most relevant categories are shown in the middle and bottom left images. The middle and bottom right images display two regions at a higher magnification, which either coincide with high attention scores or are relevant to the associated category. The patterns in the selected examples were seen across multiple lesions of the same category. Predicted probabilities and attention maps were obtained from a single instance of the classification model (1 out of 5 in the ensemble) based on features extracted using H-optimus-1. To obtain a separate attention map for each category, we modified the network architecture of the classification model (see Methods). \textbf{a}, A superficial spreading melanoma with a presumed pre-existing nevus, correctly predicted as a combination of malignant and benign. \textbf{b}, A BAP1-inactivated melanocytoma with a dermal nevus in the background, correctly predicted as a combination of intermediate and benign. \textbf{c}, A cellular blue nevus (i.e., a low-grade melanocytoma) with a regular blue nevus above, correctly predicted as a combination of intermediate and benign. \textbf{d}, A Spitz melanocytoma, for which none of the predicted probabilities reached the classification threshold of the diagnostic category.}
    \label{fig:diagnostic_categor_attn_maps}
\end{figure}

\newpage
\begin{figure}[H]
    \centering
    \includegraphics[width=0.5\linewidth]{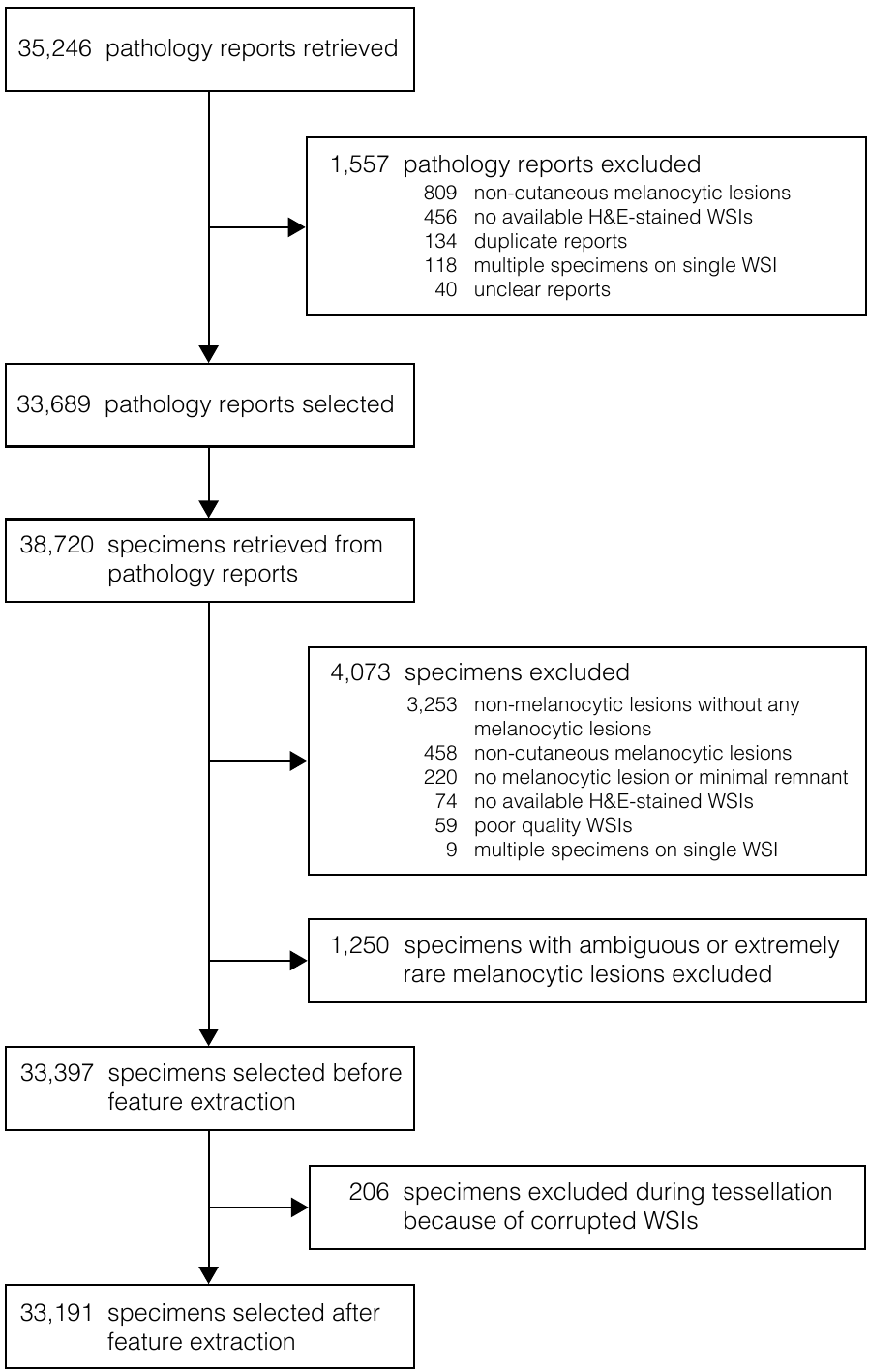}
    \caption{\textbf{Specimen selection.} Flowchart of the specimen selection process with exclusion criteria.}
    \label{fig:flow_chart}
\end{figure}

\newpage
\section*{Supplementary Material}

\renewcommand{\figurename}{Supplementary Figure}
\setcounter{figure}{0}
\renewcommand{\thefigure}{\arabic{figure}}
\renewcommand{\theHfigure}{supp.\arabic{figure}}

\renewcommand{\tablename}{Supplementary Table}
\setcounter{table}{0}
\renewcommand{\thetable}{\arabic{table}}
\renewcommand{\theHtable}{supptab.\arabic{table}}

\begin{figure}[H]
    \centering
    \includegraphics[width=0.95\linewidth]{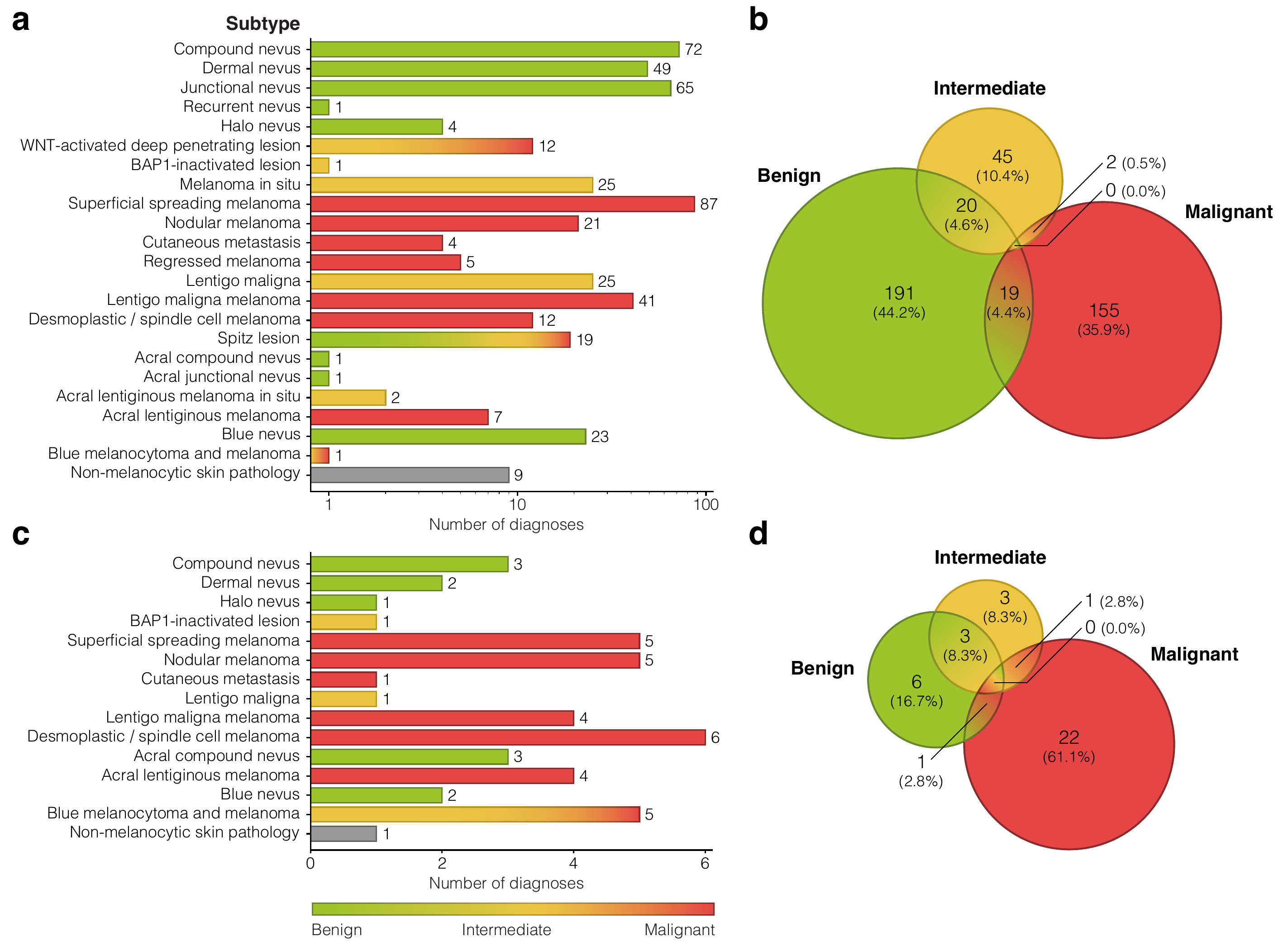}
    \caption{Specimen characteristics of the LUMC and MDACC datasets. \textbf{a},\textbf{c}, Distribution of melanocytic lesion subtypes in the LUMC (\textbf{a}) and MDACC (\textbf{c}) datasets. The colors denote the diagnostic categories. Subtypes spanning multiple categories are shown with a color gradient. The counts represent the number of lesions with the assigned subtype. Some lesions have multiple assigned subtypes. Note that the horizontal axis scales logarithmically. \textbf{b},\textbf{d}, Distribution of the diagnostic categories of melanocytic lesions in the LUMC (\textbf{b}) and MDACC (\textbf{d}) datasets.}
    \label{fig:case_counts_LUMC_MDACC}
\end{figure}

\newpage

\begin{figure}[H]
    \centering
    \includegraphics[width=0.95\linewidth]{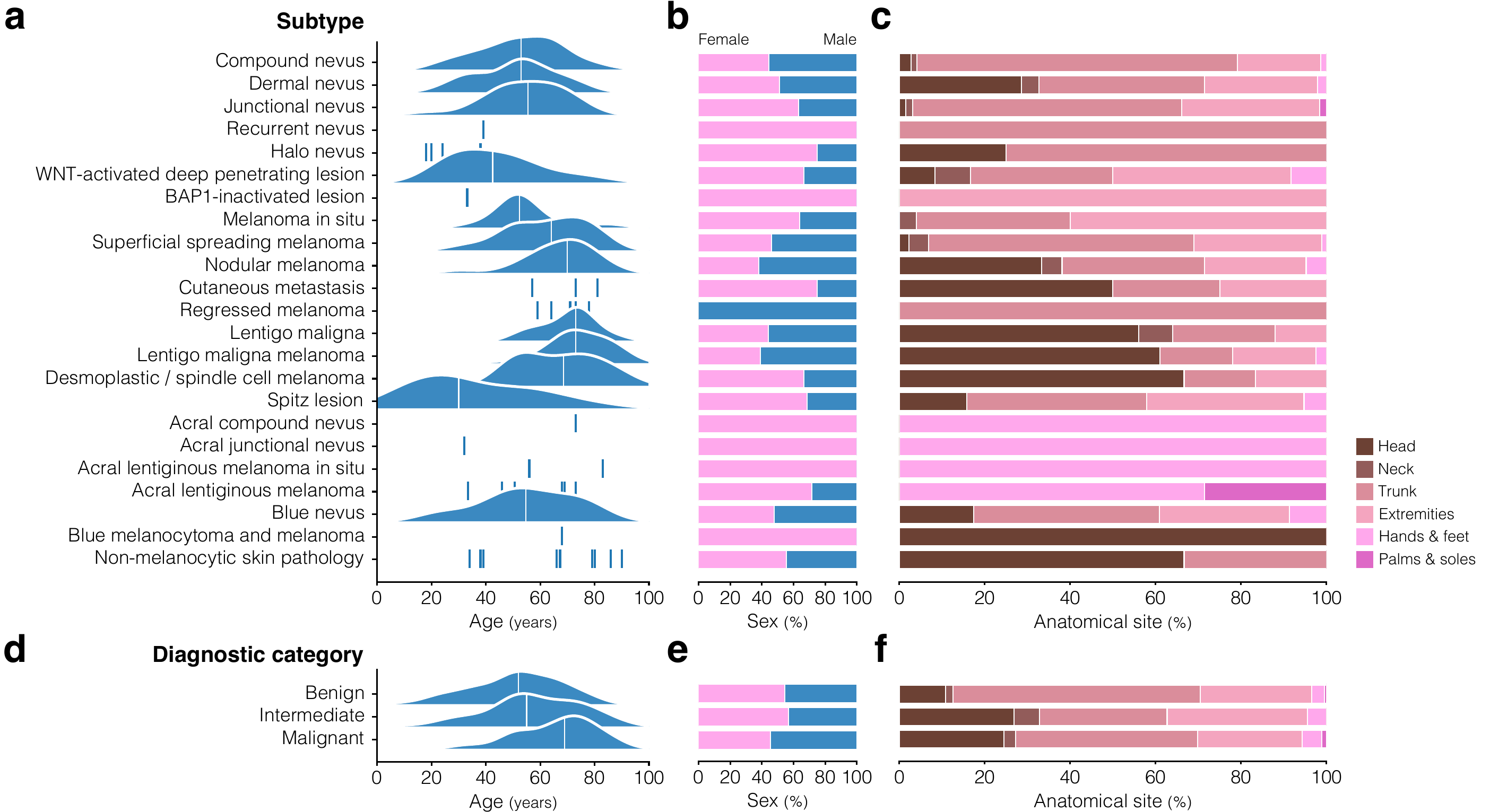}
    \caption{Patient characteristics for the LUMC dataset. \textbf{a--c}, Distribution of patient age at presentation (showing individual data points for subtypes with fewer than 10 lesions in the dataset) (\textbf{a}), sex (\textbf{b}), and anatomical site (\textbf{c}) stratified per cutaneous melanocytic lesion subtype. \textbf{d--f}, Distribution of patient age at presentation (\textbf{d}), sex (\textbf{e}), and anatomical site (\textbf{f}) stratified per cutaneous melanocytic lesion diagnostic category. Lesions were classified as acral when located on the palms, on the soles, or in the nail unit. Lesions with the hand or foot as the reported anatomical site were classified as acral only if histology showed a thick stratum corneum.}
    \label{fig:patient_statistics_LUMC}
\end{figure}

\begin{figure}[H]
    \centering
    \includegraphics[width=0.95\linewidth]{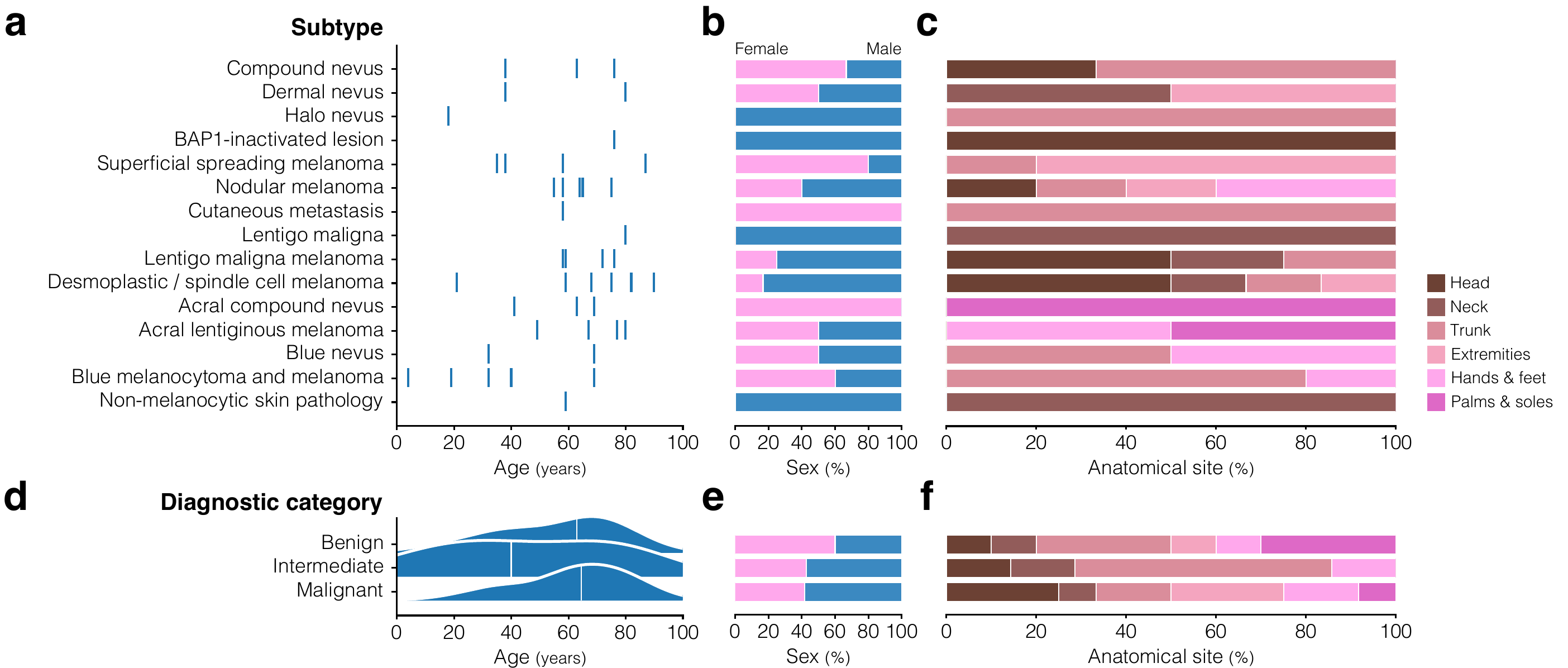}
    \caption{Patient characteristics for the MDACC dataset. \textbf{a--c}, Distribution of patient age at presentation (showing individual data points for subtypes with fewer than 10 lesions in the dataset) (\textbf{a}), sex (\textbf{b}), and anatomical site (\textbf{c}) stratified per cutaneous melanocytic lesion subtype. \textbf{d--f}, Distribution of patient age at presentation (\textbf{d}), sex (\textbf{e}), and anatomical site (\textbf{f}) stratified per cutaneous melanocytic lesion diagnostic category. Lesions were classified as acral when located on the palms, on the soles, or in the nail unit. Lesions with the hand or foot as the reported anatomical site were classified as acral only if histology showed a thick stratum corneum.}
    \label{fig:patient_statistics_MDACC}
\end{figure}

\newpage

\begin{figure}[H]
    \centering
    \includegraphics[width=\linewidth]{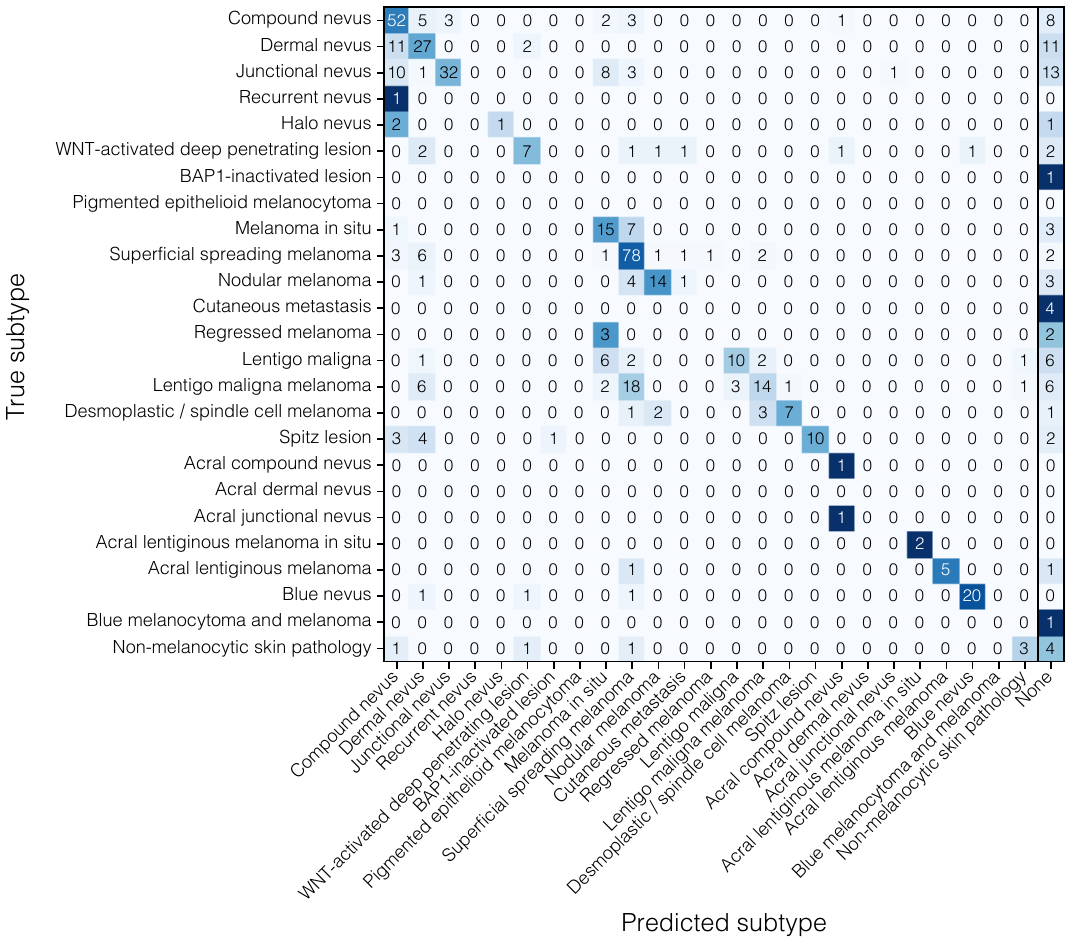}
    \caption{Cutaneous melanocytic lesion subtype predictions on the LUMC dataset. Multi-label confusion matrices showing the predictive performance based on features extracted with H-optimus-1.}
    \label{fig:confusion_LUMC}
\end{figure}

\newpage
\begin{figure}[H]
    \centering
    \includegraphics[width=\linewidth]{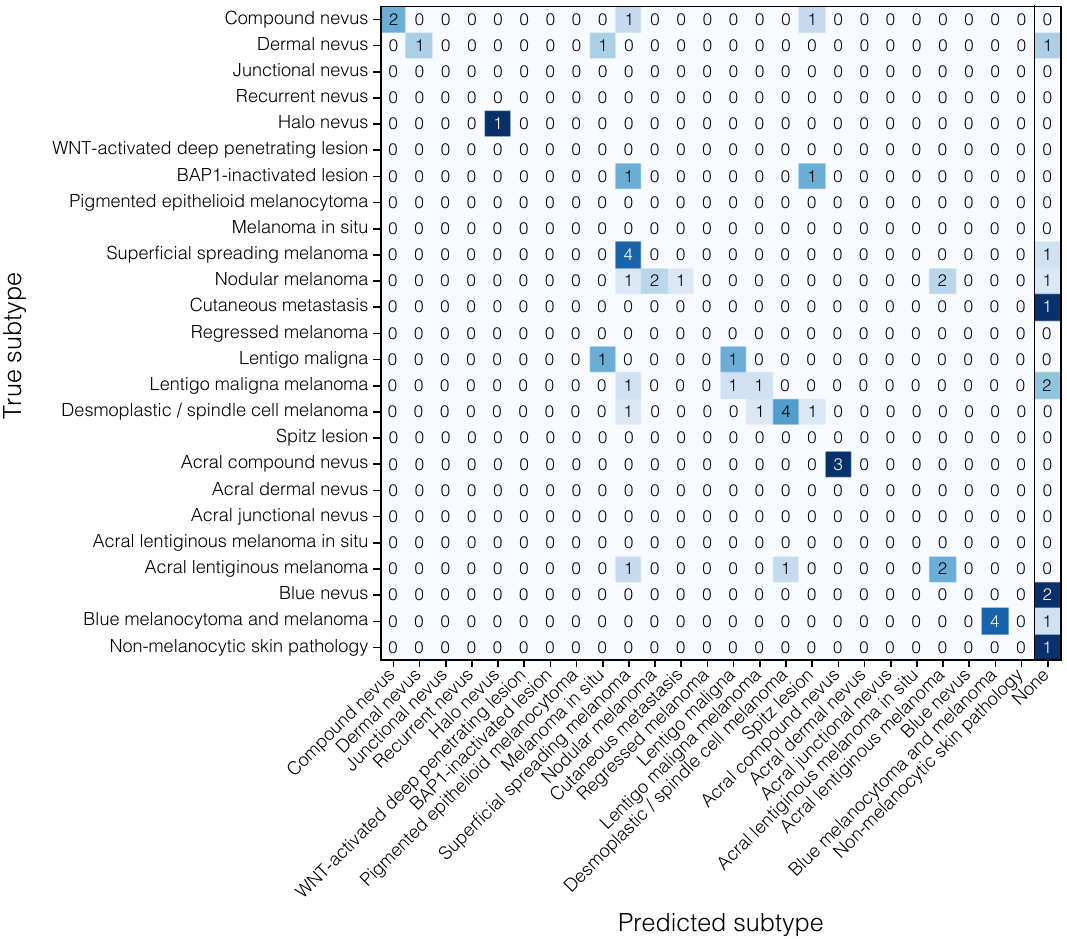}
    \caption{Cutaneous melanocytic lesion subtype predictions on the MDACC dataset. Multi-label confusion matrices showing the predictive performance based on features extracted with H-optimus-1.}
    \label{fig:confusion_MDACC}
\end{figure}

\newpage

\begin{table}[H]  
\centering
\resizebox{\textwidth}{!}{%
\begin{tabular}{@{}ccccccc@{}}
\toprule\toprule
\multirow{2}{*}{Foundation model} & \multicolumn{3}{c}{F1-score}                                    & \multicolumn{3}{c}{Accuracy}                                    \\ \cmidrule(l){2-4}\cmidrule(l){5-7}  
                       & Micro avg.           & Macro avg.          & Weighted avg.       & Top-1               & Top-2               & Top-3               \\ \midrule
ImageNet-21K               & 0.467~~{\scriptsize(0.456--0.477)}  & 0.105~~{\scriptsize(0.096--0.113)} & 0.489~~{\scriptsize(0.477--0.500)} & 0.593~~{\scriptsize(0.581--0.605)} & 0.816~~{\scriptsize(0.807--0.825)} & 0.872~~{\scriptsize(0.864--0.879)} \\
DINOv2 LVD-142M                 & 0.650~~{\scriptsize(0.639--0.661)}  & 0.461~~{\scriptsize(0.425--0.489)} & 0.699~~{\scriptsize(0.689--0.710)} & 0.765~~{\scriptsize(0.755--0.775)} & 0.934~~{\scriptsize(0.928--0.939)} & 0.967~~{\scriptsize(0.963--0.971)} \\ 
Melan-DINOv2                    & 0.741~~{\scriptsize(0.731--0.751)}  & 0.545~~{\scriptsize(0.508--0.574)} & 0.760~~{\scriptsize(0.750--0.770)} & 0.805~~{\scriptsize(0.795--0.814)} & 0.957~~{\scriptsize(0.953--0.961)} & 0.980~~{\scriptsize(0.977--0.983)}  \\
CONCHv1.5              & 0.720~~{\scriptsize(0.710--0.731)}  & 0.548~~{\scriptsize(0.505--0.578)} & 0.751~~{\scriptsize(0.741--0.761)} & 0.791~~{\scriptsize(0.781--0.801)} & 0.954~~{\scriptsize(0.949--0.958)} & 0.979~~{\scriptsize(0.975--0.982)} \\
UNI2-h                 & 0.715~~{\scriptsize(0.705--0.726)}  & 0.561~~{\scriptsize(0.523--0.592)} & 0.758~~{\scriptsize(0.748--0.768)} & 0.806~~{\scriptsize(0.797--0.816)} & 0.955~~{\scriptsize(0.950--0.959)} & 0.978~~{\scriptsize(0.975--0.981)} \\
Virchow2               & 0.703~~{\scriptsize(0.693--0.714)}  & 0.575~~{\scriptsize(0.531--0.606)} & 0.751~~{\scriptsize(0.741--0.761)} & 0.803~~{\scriptsize(0.793--0.812)} & 0.956~~{\scriptsize(0.951--0.960)} & 0.980~~{\scriptsize(0.976--0.983)}  \\
H-optimus-1            & 0.749~~{\scriptsize(0.740--0.760)}  & 0.590~~{\scriptsize(0.547--0.621)} & 0.770~~{\scriptsize(0.760--0.780)} & 0.807~~{\scriptsize(0.798--0.817)} & 0.960~~{\scriptsize(0.955--0.964)} & 0.982~~{\scriptsize(0.979--0.985)} \\
Distilled ViT-B                  & 0.701~~{\scriptsize(0.691--0.712)}  & 0.574~~{\scriptsize(0.529--0.607)} & 0.751~~{\scriptsize(0.741--0.761)} & 0.806~~{\scriptsize(0.797--0.815)} & 0.956~~{\scriptsize(0.952--0.961)} & 0.979~~{\scriptsize(0.975--0.982)} \\
Distilled ViT-S                  & 0.726~~{\scriptsize(0.716--0.736)}  & 0.552~~{\scriptsize(0.510--0.585)} & 0.762~~{\scriptsize(0.751--0.771)} & 0.802~~{\scriptsize(0.792--0.811)} & 0.956~~{\scriptsize(0.952--0.961)} & 0.979~~{\scriptsize(0.976--0.982)} \\
Distilled ViT-T                  & 0.711~~{\scriptsize(0.701--0.721)}  & 0.542~~{\scriptsize(0.500--0.576)} & 0.747~~{\scriptsize(0.737--0.757)} & 0.790~~{\scriptsize(0.781--0.800)} & 0.952~~{\scriptsize(0.948--0.957)} & 0.978~~{\scriptsize(0.974--0.981)} \\
\bottomrule\bottomrule
\end{tabular}
}
\caption{Results of the subtype prediction task on the UMCU evaluation set. 95\% CIs are reported in parentheses.}
\label{tab:subtype_prediction_UMCU}
\end{table}

\begin{table}[H]
\centering
\resizebox{\textwidth}{!}{%
\begin{tabular}{@{}ccccccc@{}}
\toprule\toprule
\multirow{2}{*}{Foundation model} & \multicolumn{3}{c}{F1-score}                                    & \multicolumn{3}{c}{Accuracy}                                    \\ \cmidrule(l){2-4}\cmidrule(l){5-7}  
                       & Micro avg.           & Macro avg.          & Weighted avg.       & Top-1               & Top-2               & Top-3               \\ \midrule
ImageNet-21K               & 0.141~~{\scriptsize(0.115--0.166)}  & 0.023~~{\scriptsize(0.019--0.028)} & 0.075~~{\scriptsize(0.056--0.096)} & 0.155~~{\scriptsize(0.123--0.190)} & 0.256~~{\scriptsize(0.218--0.295)} & 0.363~~{\scriptsize(0.320--0.407)} \\
DINOv2 LVD-142M           & 0.382~~{\scriptsize(0.341--0.421)}  & 0.278~~{\scriptsize(0.238--0.322)} & 0.415~~{\scriptsize(0.368--0.456)} & 0.493~~{\scriptsize(0.447--0.542)} & 0.637~~{\scriptsize(0.594--0.679)} & 0.726~~{\scriptsize(0.685--0.766)} \\ 
Melan-DINOv2              & 0.463~~{\scriptsize(0.418--0.502)}  & 0.358~~{\scriptsize(0.306--0.398)} & 0.503~~{\scriptsize(0.452--0.542)} & 0.606~~{\scriptsize(0.560--0.651)} & 0.736~~{\scriptsize(0.697--0.775)} & 0.817~~{\scriptsize(0.782--0.851)}  \\
CONCHv1.5                 & 0.522~~{\scriptsize(0.476--0.561)}  & 0.437~~{\scriptsize(0.360--0.481)} & 0.575~~{\scriptsize(0.522--0.612)} & 0.627~~{\scriptsize(0.581--0.674)} & 0.772~~{\scriptsize(0.734--0.810)} & 0.848~~{\scriptsize(0.815--0.880)} \\
UNI2-h                    & 0.509~~{\scriptsize(0.464--0.547)}  & 0.369~~{\scriptsize(0.329--0.402)} & 0.542~~{\scriptsize(0.490--0.581)} & 0.625~~{\scriptsize(0.579--0.669)} & 0.751~~{\scriptsize(0.713--0.789)} & 0.829~~{\scriptsize(0.795--0.862)} \\
Virchow2                  & 0.486~~{\scriptsize(0.440--0.526)}  & 0.303~~{\scriptsize(0.259--0.339)} & 0.509~~{\scriptsize(0.457--0.550)} & 0.600~~{\scriptsize(0.553--0.646)} & 0.740~~{\scriptsize(0.700--0.779)} & 0.796~~{\scriptsize(0.758--0.832)}  \\
H-optimus-1               & 0.567~~{\scriptsize(0.524--0.605)}  & 0.449~~{\scriptsize(0.402--0.492)} & 0.595~~{\scriptsize(0.548--0.632)} & 0.681~~{\scriptsize(0.637--0.725)} & 0.789~~{\scriptsize(0.753--0.825)} & 0.882~~{\scriptsize(0.852--0.910)} \\
Distilled ViT-B           & 0.543~~{\scriptsize(0.497--0.583)}  & 0.419~~{\scriptsize(0.363--0.460)} & 0.584~~{\scriptsize(0.532--0.623)} & 0.660~~{\scriptsize(0.613--0.704)} & 0.786~~{\scriptsize(0.749--0.822)} & 0.877~~{\scriptsize(0.847--0.905)} \\
Distilled ViT-S           & 0.544~~{\scriptsize(0.501--0.582)}  & 0.419~~{\scriptsize(0.353--0.459)} & 0.593~~{\scriptsize(0.543--0.629)} & 0.664~~{\scriptsize(0.618--0.708)} & 0.810~~{\scriptsize(0.774--0.844)} & 0.872~~{\scriptsize(0.841--0.900)} \\
Distilled ViT-T           & 0.502~~{\scriptsize(0.457--0.541)}  & 0.377~~{\scriptsize(0.318--0.423)} & 0.528~~{\scriptsize(0.474--0.569)} & 0.606~~{\scriptsize(0.560--0.653)} & 0.743~~{\scriptsize(0.705--0.781)} & 0.831~~{\scriptsize(0.796--0.863)} \\
\bottomrule\bottomrule
\end{tabular}
}
\caption{Results of the subtype prediction task on the LUMC dataset. 95\% CIs are reported in parentheses.}
\label{tab:subtype_prediction_LUMC}
\end{table}

\begin{table}[H]
\centering
\resizebox{\textwidth}{!}{%
\begin{tabular}{@{}ccccccc@{}}
\toprule\toprule
\multirow{2}{*}{Foundation model} & \multicolumn{3}{c}{F1-score}                                    & \multicolumn{3}{c}{Accuracy}                                    \\ \cmidrule(l){2-4}\cmidrule(l){5-7}  
                       & Micro avg.           & Macro avg.          & Weighted avg.       & Top-1               & Top-2               & Top-3               \\ \midrule
ImageNet-21K               & 0.041~~{\scriptsize(0.000--0.091)}  & 0.019~~{\scriptsize(0.000--0.039)} & 0.025~~{\scriptsize(0.000--0.073)} & 0.056~~{\scriptsize(0.000--0.139)} & 0.125~~{\scriptsize(0.042--0.222)} & 0.181~~{\scriptsize(0.069--0.306)} \\
DINOv2 LVD-142M           & 0.294~~{\scriptsize(0.191--0.365)}  & 0.315~~{\scriptsize(0.226--0.360)} & 0.370~~{\scriptsize(0.231--0.443)} & 0.500~~{\scriptsize(0.333--0.667)} & 0.694~~{\scriptsize(0.542--0.833)} & 0.824~~{\scriptsize(0.704--0.931)} \\ 
Melan-DINOv2              & 0.440~~{\scriptsize(0.310--0.520)}  & 0.407~~{\scriptsize(0.291--0.460)} & 0.462~~{\scriptsize(0.309--0.540)} & 0.611~~{\scriptsize(0.444--0.750)} & 0.736~~{\scriptsize(0.597--0.861)} & 0.870~~{\scriptsize(0.750--0.972)}  \\
CONCHv1.5                 & 0.521~~{\scriptsize(0.404--0.612)}  & 0.534~~{\scriptsize(0.438--0.588)} & 0.533~~{\scriptsize(0.408--0.630)} & 0.639~~{\scriptsize(0.472--0.778)} & 0.764~~{\scriptsize(0.625--0.889)} & 0.875~~{\scriptsize(0.764--0.972)} \\
UNI2-h                    & 0.553~~{\scriptsize(0.440--0.660)}  & 0.582~~{\scriptsize(0.477--0.648)} & 0.598~~{\scriptsize(0.462--0.701)} & 0.722~~{\scriptsize(0.583--0.861)} & 0.833~~{\scriptsize(0.694--0.944)} & 0.917~~{\scriptsize(0.806--1.000)} \\
Virchow2                  & 0.500~~{\scriptsize(0.368--0.608)}  & 0.547~~{\scriptsize(0.453--0.616)} & 0.550~~{\scriptsize(0.408--0.658)} & 0.722~~{\scriptsize(0.583--0.861)} & 0.792~~{\scriptsize(0.653--0.917)} & 0.889~~{\scriptsize(0.792--0.972)}  \\
H-optimus-1               & 0.521~~{\scriptsize(0.373--0.617)}  & 0.497~~{\scriptsize(0.400--0.551)} & 0.557~~{\scriptsize(0.400--0.648)} & 0.722~~{\scriptsize(0.556--0.861)} & 0.792~~{\scriptsize(0.653--0.917)} & 0.889~~{\scriptsize(0.778--0.972)} \\
Distilled ViT-B           & 0.489~~{\scriptsize(0.354--0.583)}  & 0.463~~{\scriptsize(0.356--0.519)} & 0.507~~{\scriptsize(0.357--0.605)} & 0.722~~{\scriptsize(0.583--0.861)} & 0.875~~{\scriptsize(0.764--0.972)} & 0.917~~{\scriptsize(0.806--1.000)} \\
Distilled ViT-S           & 0.511~~{\scriptsize(0.348--0.600)}  & 0.475~~{\scriptsize(0.354--0.543)} & 0.574~~{\scriptsize(0.390--0.656)} & 0.694~~{\scriptsize(0.528--0.833)} & 0.833~~{\scriptsize(0.708--0.944)} & 0.880~~{\scriptsize(0.769--0.972)} \\
Distilled ViT-T           & 0.426~~{\scriptsize(0.298--0.500)}  & 0.371~~{\scriptsize(0.261--0.421)} & 0.447~~{\scriptsize(0.287--0.521)} & 0.639~~{\scriptsize(0.472--0.778)} & 0.819~~{\scriptsize(0.694--0.931)} & 0.852~~{\scriptsize(0.736--0.949)} \\
\bottomrule\bottomrule
\end{tabular}
}
\caption{Results of the subtype prediction task on the MDACC dataset. 95\% CIs are reported in parentheses.}
\label{tab:subtype_prediction_MDACC}
\end{table}

\newpage

\begin{table}[H]   
\centering
\resizebox{\textwidth}{!}{%
\begin{tabular}{@{}ccccccc@{}}
\toprule\toprule
\multirow{2}{*}{Foundation model} & \multicolumn{3}{c}{F1-score}                                    & \multicolumn{3}{c}{Accuracy}                                    \\ \cmidrule(l){2-4}\cmidrule(l){5-7} 
                       & Micro avg.           & Macro avg.          & Weighted avg.       & Top-1               & Top-2               & Top-3               \\ \midrule
ImageNet-21K                & 0.512~~{\scriptsize(0.500--0.523)}  & 0.157~~{\scriptsize(0.141--0.171)} & 0.527~~{\scriptsize(0.515--0.539)} & 0.606~~{\scriptsize(0.594--0.617)} & 0.828~~{\scriptsize(0.819--0.836)} & 0.890~~{\scriptsize(0.883--0.897)} \\
DINOv2 LVD-142M            & 0.649~~{\scriptsize(0.638--0.660)}  & 0.470~~{\scriptsize(0.430--0.498)} & 0.703~~{\scriptsize(0.692--0.713)} & 0.766~~{\scriptsize(0.756--0.776)} & 0.936~~{\scriptsize(0.930--0.941)} & 0.968~~{\scriptsize(0.964--0.972)} \\ 
Melan-DINOv2               & 0.721~~{\scriptsize(0.710--0.731)}  & 0.544~~{\scriptsize(0.504--0.574)} & 0.756~~{\scriptsize(0.746--0.766)} & 0.801~~{\scriptsize(0.792--0.810)} & 0.955~~{\scriptsize(0.950--0.959)} & 0.978~~{\scriptsize(0.974--0.981)}  \\
CONCHv1.5                  & 0.730~~{\scriptsize(0.720--0.741)}  & 0.568~~{\scriptsize(0.524--0.600)} & 0.752~~{\scriptsize(0.742--0.762)} & 0.791~~{\scriptsize(0.781--0.800)} & 0.954~~{\scriptsize(0.949--0.958)} & 0.979~~{\scriptsize(0.976--0.982)} \\
UNI2-h                     & 0.739~~{\scriptsize(0.729--0.749)}  & 0.567~~{\scriptsize(0.529--0.598)} & 0.763~~{\scriptsize(0.753--0.773)} & 0.804~~{\scriptsize(0.794--0.813)} & 0.955~~{\scriptsize(0.950--0.959)} & 0.979~~{\scriptsize(0.975--0.982)} \\
Virchow2                   & 0.720~~{\scriptsize(0.710--0.731)}  & 0.547~~{\scriptsize(0.509--0.575)} & 0.757~~{\scriptsize(0.747--0.767)} & 0.800~~{\scriptsize(0.790--0.809)} & 0.955~~{\scriptsize(0.950--0.959)} & 0.980~~{\scriptsize(0.977--0.983)}  \\
H-optimus-1                & 0.698~~{\scriptsize(0.688--0.709)}  & 0.573~~{\scriptsize(0.529--0.605)} & 0.752~~{\scriptsize(0.742--0.762)} & 0.805~~{\scriptsize(0.796--0.814)} & 0.960~~{\scriptsize(0.956--0.964)} & 0.983~~{\scriptsize(0.980--0.986)} \\
Distilled ViT-B            & 0.721~~{\scriptsize(0.711--0.732)}  & 0.579~~{\scriptsize(0.543--0.608)} & 0.755~~{\scriptsize(0.744--0.765)} & 0.803~~{\scriptsize(0.794--0.813)} & 0.957~~{\scriptsize(0.953--0.962)} & 0.980~~{\scriptsize(0.976--0.983)} \\
Distilled ViT-S            & 0.718~~{\scriptsize(0.708--0.729)}  & 0.555~~{\scriptsize(0.513--0.588)} & 0.753~~{\scriptsize(0.742--0.763)} & 0.803~~{\scriptsize(0.794--0.813)} & 0.954~~{\scriptsize(0.950--0.959)} & 0.980~~{\scriptsize(0.976--0.983)} \\
Distilled ViT-T            & 0.732~~{\scriptsize(0.722--0.742)}  & 0.546~~{\scriptsize(0.506--0.577)} & 0.753~~{\scriptsize(0.742--0.762)} & 0.791~~{\scriptsize(0.781--0.800)} & 0.953~~{\scriptsize(0.949--0.958)} & 0.977~~{\scriptsize(0.974--0.980)} \\
\bottomrule\bottomrule
\end{tabular}
}
\caption{Results of the subtype prediction task with clinical features as additional input on the UMCU evaluation set. 95\% CIs are reported in parentheses.}
\label{tab:subtype_prediction_UMCU_clinical}
\end{table}

\begin{table}[H]
\centering
\resizebox{\textwidth}{!}{%
\begin{tabular}{@{}ccccccc@{}}
\toprule\toprule
\multirow{2}{*}{Foundation model} & \multicolumn{3}{c}{F1-score}                                    & \multicolumn{3}{c}{Accuracy}                                    \\ \cmidrule(l){2-4}\cmidrule(l){5-7}  
                       & Micro avg.           & Macro avg.          & Weighted avg.       & Top-1               & Top-2               & Top-3               \\ \midrule
ImageNet-21K             & 0.163~~{\scriptsize(0.134--0.190)}  & 0.036~~{\scriptsize(0.029--0.044)} & 0.111~~{\scriptsize(0.087--0.136)} & 0.171~~{\scriptsize(0.137--0.208)} & 0.277~~{\scriptsize(0.237--0.317)} & 0.409~~{\scriptsize(0.365--0.454)} \\
DINOv2 LVD-142M         & 0.392~~{\scriptsize(0.350--0.429)}  & 0.281~~{\scriptsize(0.244--0.309)} & 0.444~~{\scriptsize(0.395--0.481)} & 0.537~~{\scriptsize(0.491--0.583)} & 0.657~~{\scriptsize(0.615--0.700)} & 0.770~~{\scriptsize(0.732--0.808)} \\ 
Melan-DINOv2            & 0.492~~{\scriptsize(0.448--0.531)}  & 0.387~~{\scriptsize(0.348--0.419)} & 0.537~~{\scriptsize(0.487--0.576)} & 0.604~~{\scriptsize(0.556--0.650)} & 0.733~~{\scriptsize(0.693--0.772)} & 0.827~~{\scriptsize(0.792--0.860)}  \\
CONCHv1.5               & 0.551~~{\scriptsize(0.508--0.588)}  & 0.439~~{\scriptsize(0.383--0.475)} & 0.591~~{\scriptsize(0.542--0.627)} & 0.646~~{\scriptsize(0.600--0.690)} & 0.778~~{\scriptsize(0.741--0.815)} & 0.858~~{\scriptsize(0.826--0.889)} \\
UNI2-h                  & 0.518~~{\scriptsize(0.476--0.556)}  & 0.427~~{\scriptsize(0.375--0.460)} & 0.541~~{\scriptsize(0.493--0.580)} & 0.625~~{\scriptsize(0.579--0.669)} & 0.731~~{\scriptsize(0.692--0.771)} & 0.841~~{\scriptsize(0.808--0.874)} \\
Virchow2                & 0.488~~{\scriptsize(0.444--0.527)}  & 0.335~~{\scriptsize(0.284--0.371)} & 0.502~~{\scriptsize(0.449--0.542)} & 0.590~~{\scriptsize(0.544--0.637)} & 0.729~~{\scriptsize(0.689--0.769)} & 0.806~~{\scriptsize(0.769--0.841)}  \\
H-optimus-1             & 0.535~~{\scriptsize(0.490--0.575)}  & 0.440~~{\scriptsize(0.394--0.483)} & 0.584~~{\scriptsize(0.534--0.624)} & 0.674~~{\scriptsize(0.630--0.718)} & 0.791~~{\scriptsize(0.755--0.826)} & 0.875~~{\scriptsize(0.845--0.903)} \\
Distilled ViT-B         & 0.553~~{\scriptsize(0.509--0.591)}  & 0.424~~{\scriptsize(0.375--0.461)} & 0.600~~{\scriptsize(0.552--0.636)} & 0.674~~{\scriptsize(0.630--0.718)} & 0.803~~{\scriptsize(0.767--0.838)} & 0.874~~{\scriptsize(0.844--0.903)} \\
Distilled ViT-S         & 0.526~~{\scriptsize(0.483--0.563)}  & 0.421~~{\scriptsize(0.371--0.458)} & 0.581~~{\scriptsize(0.532--0.618)} & 0.671~~{\scriptsize(0.625--0.715)} & 0.801~~{\scriptsize(0.765--0.836)} & 0.850~~{\scriptsize(0.817--0.881)} \\
Distilled ViT-T         & 0.511~~{\scriptsize(0.465--0.550)}  & 0.340~~{\scriptsize(0.282--0.385)} & 0.535~~{\scriptsize(0.482--0.575)} & 0.616~~{\scriptsize(0.572--0.662)} & 0.750~~{\scriptsize(0.712--0.789)} & 0.826~~{\scriptsize(0.791--0.860)} \\
\bottomrule\bottomrule
\end{tabular}
}
\caption{Results of the subtype prediction task with clinical features as additional input on the LUMC dataset. 95\% CIs are reported in parentheses.}
\label{tab:subtype_prediction_LUMC_clinical}
\end{table}

\begin{table}[H]
\centering
\resizebox{\textwidth}{!}{%
\begin{tabular}{@{}ccccccc@{}}
\toprule\toprule
\multirow{2}{*}{Foundation model} & \multicolumn{3}{c}{F1-score}                                    & \multicolumn{3}{c}{Accuracy}                                    \\ \cmidrule(l){2-4}\cmidrule(l){5-7}  
                       & Micro avg.           & Macro avg.          & Weighted avg.       & Top-1               & Top-2               & Top-3               \\ \midrule
ImageNet-21K              & 0.163~~{\scriptsize(0.059--0.240)}  & 0.112~~{\scriptsize(0.044--0.163)} & 0.165~~{\scriptsize(0.053--0.246)} & 0.250~~{\scriptsize(0.111--0.389)} & 0.306~~{\scriptsize(0.167--0.458)} & 0.361~~{\scriptsize(0.208--0.514)} \\
DINOv2 LVD-142M          & 0.348~~{\scriptsize(0.227--0.444)}  & 0.321~~{\scriptsize(0.242--0.403)} & 0.392~~{\scriptsize(0.239--0.493)} & 0.611~~{\scriptsize(0.444--0.778)} & 0.736~~{\scriptsize(0.597--0.861)} & 0.810~~{\scriptsize(0.685--0.917)} \\ 
Melan-DINOv2             & 0.479~~{\scriptsize(0.339--0.563)}  & 0.432~~{\scriptsize(0.325--0.507)} & 0.534~~{\scriptsize(0.373--0.623)} & 0.667~~{\scriptsize(0.500--0.806)} & 0.764~~{\scriptsize(0.625--0.889)} & 0.907~~{\scriptsize(0.806--0.991)}  \\
CONCHv1.5                & 0.511~~{\scriptsize(0.370--0.583)}  & 0.465~~{\scriptsize(0.351--0.512)} & 0.569~~{\scriptsize(0.419--0.636)} & 0.667~~{\scriptsize(0.500--0.806)} & 0.833~~{\scriptsize(0.708--0.944)} & 0.958~~{\scriptsize(0.889--1.000)} \\
UNI2-h                   & 0.510~~{\scriptsize(0.375--0.580)}  & 0.503~~{\scriptsize(0.398--0.540)} & 0.555~~{\scriptsize(0.408--0.628)} & 0.806~~{\scriptsize(0.667--0.917)} & 0.875~~{\scriptsize(0.764--0.972)} & 0.931~~{\scriptsize(0.847--1.000)} \\
Virchow2                 & 0.551~~{\scriptsize(0.451--0.660)}  & 0.588~~{\scriptsize(0.490--0.664)} & 0.574~~{\scriptsize(0.452--0.679)} & 0.667~~{\scriptsize(0.500--0.806)} & 0.819~~{\scriptsize(0.694--0.931)} & 0.944~~{\scriptsize(0.861--1.000)}  \\
H-optimus-1              & 0.578~~{\scriptsize(0.429--0.660)}  & 0.561~~{\scriptsize(0.467--0.621)} & 0.597~~{\scriptsize(0.442--0.692)} & 0.722~~{\scriptsize(0.556--0.861)} & 0.778~~{\scriptsize(0.639--0.917)} & 0.944~~{\scriptsize(0.861--1.000)} \\
Distilled ViT-B          & 0.547~~{\scriptsize(0.433--0.646)}  & 0.561~~{\scriptsize(0.479--0.612)} & 0.582~~{\scriptsize(0.461--0.679)} & 0.639~~{\scriptsize(0.472--0.778)} & 0.819~~{\scriptsize(0.694--0.931)} & 0.880~~{\scriptsize(0.769--0.972)} \\
Distilled ViT-S          & 0.511~~{\scriptsize(0.353--0.605)}  & 0.501~~{\scriptsize(0.390--0.558)} & 0.542~~{\scriptsize(0.372--0.635)} & 0.667~~{\scriptsize(0.500--0.806)} & 0.806~~{\scriptsize(0.681--0.917)} & 0.838~~{\scriptsize(0.718--0.944)} \\
Distilled ViT-T          & 0.417~~{\scriptsize(0.288--0.510)}  & 0.354~~{\scriptsize(0.253--0.414)} & 0.425~~{\scriptsize(0.267--0.517)} & 0.583~~{\scriptsize(0.417--0.750)} & 0.694~~{\scriptsize(0.542--0.833)} & 0.782~~{\scriptsize(0.648--0.903)} \\
\bottomrule\bottomrule
\end{tabular}
}
\caption{Results of the subtype prediction task with clinical features as additional input on the MDACC dataset. 95\% CIs are reported in parentheses.}
\label{tab:subtype_prediction_MDACC_clinical}
\end{table}

\newpage

\begin{table}[H]   
\centering
\resizebox{0.75\textwidth}{!}{%
\begin{tabular}{@{}ccccc@{}}
\toprule\toprule
\multirow{2}{*}{Foundation model} & \multicolumn{3}{c}{F1-score}                                    & \multirow{2}{*}{Accuracy}                                    \\ \cmidrule(l){2-4} 
                       & Micro avg.           & Macro avg.          & Weighted avg.       & \\ \midrule
ImageNet-21K             & 0.791~~{\scriptsize(0.781--0.800)}  & 0.489~~{\scriptsize(0.475--0.502)} & 0.824~~{\scriptsize(0.816--0.832)} & 0.801~~{\scriptsize(0.791--0.810)} \\
DINOv2 LVD-142M         & 0.913~~{\scriptsize(0.906--0.920)}  & 0.740~~{\scriptsize(0.720--0.760)} & 0.933~~{\scriptsize(0.928--0.939)} & 0.916~~{\scriptsize(0.910--0.923)} \\
Melan-DINOv2            & 0.918~~{\scriptsize(0.911--0.925)}  & 0.782~~{\scriptsize(0.761--0.801)} & 0.941~~{\scriptsize(0.936--0.946)} & 0.922~~{\scriptsize(0.916--0.928)} \\
CONCHv1.5               & 0.917~~{\scriptsize(0.910--0.924)}  & 0.784~~{\scriptsize(0.764--0.803)} & 0.940~~{\scriptsize(0.934--0.945)} & 0.920~~{\scriptsize(0.913--0.926)} \\
UNI2-h                  & 0.922~~{\scriptsize(0.915--0.928)}  & 0.793~~{\scriptsize(0.772--0.812)} & 0.944~~{\scriptsize(0.939--0.949)} & 0.926~~{\scriptsize(0.920--0.932)} \\
Virchow2                & 0.924~~{\scriptsize(0.918--0.931)}  & 0.786~~{\scriptsize(0.766--0.805)} & 0.942~~{\scriptsize(0.937--0.947)} & 0.926~~{\scriptsize(0.920--0.932)} \\
H-optimus-1             & 0.929~~{\scriptsize(0.923--0.935)}  & 0.797~~{\scriptsize(0.777--0.816)} & 0.947~~{\scriptsize(0.942--0.952)} & 0.931~~{\scriptsize(0.925--0.937)} \\ 
Distilled ViT-B         & 0.932~~{\scriptsize(0.926--0.938)}  & 0.786~~{\scriptsize(0.765--0.805)} & 0.947~~{\scriptsize(0.941--0.952)} & 0.934~~{\scriptsize(0.928--0.940)} \\
Distilled ViT-S         & 0.918~~{\scriptsize(0.912--0.925)}  & 0.782~~{\scriptsize(0.761--0.802)} & 0.942~~{\scriptsize(0.936--0.947)} & 0.923~~{\scriptsize(0.916--0.929)} \\
Distilled ViT-T         & 0.914~~{\scriptsize(0.907--0.920)}  & 0.767~~{\scriptsize(0.747--0.785)} & 0.936~~{\scriptsize(0.930--0.941)} & 0.916~~{\scriptsize(0.909--0.922)} \\
\bottomrule\bottomrule
\end{tabular}
}
\caption{Results of the diagnostic category prediction task on the UMCU evaluation set. 95\% CIs are reported in parentheses.}
\label{tab:diagnostic_category_UMCU}
\end{table}

\begin{table}[H]
\centering
\resizebox{0.75\textwidth}{!}{%
\begin{tabular}{@{}ccccc@{}}
\toprule\toprule
\multirow{2}{*}{Foundation model} & \multicolumn{3}{c}{F1-score}                                    & \multirow{2}{*}{Accuracy}                                    \\ \cmidrule(l){2-4} 
                       & Micro avg.           & Macro avg.          & Weighted avg.       & \\ \midrule
ImageNet-21K              & 0.484~~{\scriptsize(0.443--0.525)}  & 0.230~~{\scriptsize(0.216--0.243)} & 0.336~~{\scriptsize(0.289--0.384)} & 0.440~~{\scriptsize(0.394--0.486)} \\
DINOv2 LVD-142M          & 0.672~~{\scriptsize(0.631--0.711)}  & 0.651~~{\scriptsize(0.605--0.695)} & 0.738~~{\scriptsize(0.701--0.775)} & 0.655~~{\scriptsize(0.611--0.699)} \\
Melan-DINOv2             & 0.705~~{\scriptsize(0.667--0.743)}  & 0.710~~{\scriptsize(0.666--0.752)} & 0.771~~{\scriptsize(0.736--0.803)} & 0.681~~{\scriptsize(0.637--0.722)} \\ 
CONCHv1.5                & 0.736~~{\scriptsize(0.699--0.773)}  & 0.737~~{\scriptsize(0.693--0.776)} & 0.791~~{\scriptsize(0.758--0.824)} & 0.720~~{\scriptsize(0.678--0.762)} \\
UNI2-h                   & 0.727~~{\scriptsize(0.689--0.765)}  & 0.743~~{\scriptsize(0.699--0.784)} & 0.791~~{\scriptsize(0.757--0.824)} & 0.713~~{\scriptsize(0.671--0.755)} \\
Virchow2                 & 0.757~~{\scriptsize(0.722--0.793)}  & 0.748~~{\scriptsize(0.705--0.789)} & 0.800~~{\scriptsize(0.767--0.833)} & 0.736~~{\scriptsize(0.694--0.778)} \\
H-optimus-1              & 0.773~~{\scriptsize(0.737--0.809)}  & 0.772~~{\scriptsize(0.730--0.811)} & 0.829~~{\scriptsize(0.798--0.858)} & 0.757~~{\scriptsize(0.715--0.796)} \\
Distilled ViT-B          & 0.771~~{\scriptsize(0.735--0.806)}  & 0.771~~{\scriptsize(0.730--0.810)} & 0.825~~{\scriptsize(0.794--0.854)} & 0.752~~{\scriptsize(0.711--0.792)} \\
Distilled ViT-S          & 0.692~~{\scriptsize(0.652--0.733)}  & 0.740~~{\scriptsize(0.697--0.781)} & 0.777~~{\scriptsize(0.742--0.810)} & 0.681~~{\scriptsize(0.637--0.725)} \\
Distilled ViT-T          & 0.717~~{\scriptsize(0.679--0.753)}  & 0.725~~{\scriptsize(0.685--0.761)} & 0.773~~{\scriptsize(0.738--0.806)} & 0.692~~{\scriptsize(0.648--0.734)} \\
\bottomrule\bottomrule
\end{tabular}
}
\caption{Results of the diagnostic category prediction task on the LUMC dataset. 95\% CIs are reported in parentheses.}
\label{tab:diagnostic_category_LUMC}
\end{table}

\begin{table}[H]
\centering
\resizebox{0.75\textwidth}{!}{%
\begin{tabular}{@{}ccccc@{}}
\toprule\toprule
\multirow{2}{*}{Foundation model} & \multicolumn{3}{c}{F1-score}                                    & \multirow{2}{*}{Accuracy}                                    \\ \cmidrule(l){2-4} 
                       & Micro avg.           & Macro avg.          & Weighted avg.       & \\ \midrule
ImageNet-21K             & 0.220~~{\scriptsize(0.105--0.333)}  & 0.169~~{\scriptsize(0.087--0.254)} & 0.149~~{\scriptsize(0.049--0.273)} & 0.139~~{\scriptsize(0.028--0.250)}  \\
DINOv2 LVD-142M         & 0.537~~{\scriptsize(0.395--0.676)}  & 0.550~~{\scriptsize(0.370--0.696)} & 0.599~~{\scriptsize(0.442--0.740)} & 0.500~~{\scriptsize(0.333--0.667)}  \\ 
Melan-DINOv2            & 0.762~~{\scriptsize(0.636--0.878)}  & 0.750~~{\scriptsize(0.567--0.886)} & 0.811~~{\scriptsize(0.672--0.920)} & 0.750~~{\scriptsize(0.583--0.889)}  \\
CONCHv1.5               & 0.750~~{\scriptsize(0.636--0.868)}  & 0.772~~{\scriptsize(0.626--0.885)} & 0.794~~{\scriptsize(0.680--0.899)} & 0.722~~{\scriptsize(0.556--0.861)}  \\
UNI2-h                  & 0.732~~{\scriptsize(0.587--0.872)}  & 0.732~~{\scriptsize(0.541--0.884)} & 0.779~~{\scriptsize(0.629--0.912)} & 0.750~~{\scriptsize(0.611--0.889)}  \\
Virchow2                & 0.786~~{\scriptsize(0.667--0.900)}  & 0.787~~{\scriptsize(0.626--0.908)} & 0.828~~{\scriptsize(0.695--0.933)} & 0.778~~{\scriptsize(0.639--0.917)}  \\
H-optimus-1             & 0.829~~{\scriptsize(0.711--0.947)}  & 0.810~~{\scriptsize(0.632--0.933)} & 0.864~~{\scriptsize(0.732--0.961)} & 0.833~~{\scriptsize(0.694--0.944)}  \\
Distilled ViT-B         & 0.791~~{\scriptsize(0.680--0.900)}  & 0.767~~{\scriptsize(0.606--0.893)} & 0.823~~{\scriptsize(0.715--0.926)} & 0.778~~{\scriptsize(0.639--0.917)}  \\
Distilled ViT-S         & 0.786~~{\scriptsize(0.682--0.895)}  & 0.814~~{\scriptsize(0.689--0.911)} & 0.832~~{\scriptsize(0.731--0.921)} & 0.750~~{\scriptsize(0.611--0.889)}  \\
Distilled ViT-T         & 0.738~~{\scriptsize(0.600--0.872)}  & 0.732~~{\scriptsize(0.540--0.872)} & 0.783~~{\scriptsize(0.636--0.906)} & 0.750~~{\scriptsize(0.611--0.889)}  \\
\bottomrule\bottomrule
\end{tabular}
}
\caption{Results of the diagnostic category prediction task on the MDACC dataset. 95\% CIs are reported in parentheses.}
\label{tab:diagnostic_category_MDACC}
\end{table}

\newpage

\begin{table}[H]
\centering
\resizebox{0.75\textwidth}{!}{%
\begin{tabular}{@{}ccccc@{}}
\toprule\toprule
\multirow{2}{*}{Foundation model} & \multicolumn{3}{c}{F1-score}                                    & \multirow{2}{*}{Accuracy}                                    \\ \cmidrule(l){2-4} 
                       & Micro avg.           & Macro avg.          & Weighted avg.       & \\ \midrule
ImageNet-21K              & 0.843~~{\scriptsize(0.835--0.852)}  & 0.534~~{\scriptsize(0.518--0.549)} & 0.857~~{\scriptsize(0.849--0.866)} & 0.844~~{\scriptsize(0.836--0.853)} \\
DINOv2 LVD-142M          & 0.902~~{\scriptsize(0.895--0.909)}  & 0.728~~{\scriptsize(0.707--0.748)} & 0.928~~{\scriptsize(0.922--0.933)} & 0.907~~{\scriptsize(0.900--0.914)} \\
Melan-DINOv2             & 0.914~~{\scriptsize(0.907--0.920)}  & 0.783~~{\scriptsize(0.762--0.803)} & 0.940~~{\scriptsize(0.935--0.945)} & 0.917~~{\scriptsize(0.911--0.924)} \\ 
CONCHv1.5                & 0.930~~{\scriptsize(0.924--0.936)}  & 0.790~~{\scriptsize(0.769--0.810)} & 0.946~~{\scriptsize(0.941--0.952)} & 0.933~~{\scriptsize(0.927--0.939)} \\
UNI2-h                   & 0.920~~{\scriptsize(0.913--0.927)}  & 0.789~~{\scriptsize(0.768--0.808)} & 0.943~~{\scriptsize(0.938--0.948)} & 0.924~~{\scriptsize(0.917--0.930)} \\
Virchow2                 & 0.921~~{\scriptsize(0.915--0.928)}  & 0.783~~{\scriptsize(0.763--0.801)} & 0.941~~{\scriptsize(0.935--0.946)} & 0.923~~{\scriptsize(0.917--0.930)} \\
H-optimus-1              & 0.931~~{\scriptsize(0.924--0.937)}  & 0.798~~{\scriptsize(0.778--0.817)} & 0.949~~{\scriptsize(0.944--0.953)} & 0.933~~{\scriptsize(0.927--0.939)} \\
Distilled ViT-B          & 0.927~~{\scriptsize(0.920--0.933)}  & 0.790~~{\scriptsize(0.770--0.810)} & 0.946~~{\scriptsize(0.940--0.951)} & 0.931~~{\scriptsize(0.925--0.937)} \\
Distilled ViT-S          & 0.920~~{\scriptsize(0.913--0.926)}  & 0.794~~{\scriptsize(0.773--0.814)} & 0.943~~{\scriptsize(0.938--0.948)} & 0.924~~{\scriptsize(0.917--0.930)} \\
Distilled ViT-T          & 0.919~~{\scriptsize(0.913--0.926)}  & 0.776~~{\scriptsize(0.756--0.795)} & 0.940~~{\scriptsize(0.935--0.946)} & 0.923~~{\scriptsize(0.916--0.929)} \\
\bottomrule\bottomrule
\end{tabular}
}
\caption{Results of the diagnostic category prediction task with clinical features as additional input on the UMCU evaluation set. 95\% CIs are reported in parentheses.}
\label{tab:diagnostic_category_UMCU_clinical}
\end{table}

\begin{table}[H]
\centering
\resizebox{0.75\textwidth}{!}{%
\begin{tabular}{@{}ccccc@{}}
\toprule\toprule
\multirow{2}{*}{Foundation model} & \multicolumn{3}{c}{F1-score}                                    & \multirow{2}{*}{Accuracy}                                    \\ \cmidrule(l){2-4} 
                       & Micro avg.           & Macro avg.          & Weighted avg.       & \\ \midrule
ImageNet-21K              & 0.495~~{\scriptsize(0.454--0.535)}  & 0.265~~{\scriptsize(0.242--0.288)} & 0.372~~{\scriptsize(0.324--0.421)} & 0.442~~{\scriptsize(0.396--0.488)}  \\
DINOv2 LVD-142M          & 0.649~~{\scriptsize(0.609--0.689)}  & 0.646~~{\scriptsize(0.601--0.688)} & 0.721~~{\scriptsize(0.684--0.758)} & 0.625~~{\scriptsize(0.579--0.669)}  \\ 
Melan-DINOv2             & 0.688~~{\scriptsize(0.648--0.728)}  & 0.718~~{\scriptsize(0.673--0.761)} & 0.769~~{\scriptsize(0.734--0.803)} & 0.669~~{\scriptsize(0.625--0.713)}  \\
CONCHv1.5                & 0.758~~{\scriptsize(0.723--0.794)}  & 0.743~~{\scriptsize(0.701--0.782)} & 0.805~~{\scriptsize(0.774--0.836)} & 0.738~~{\scriptsize(0.697--0.780)}  \\
UNI2-h                   & 0.733~~{\scriptsize(0.696--0.772)}  & 0.751~~{\scriptsize(0.708--0.792)} & 0.797~~{\scriptsize(0.763--0.830)} & 0.720~~{\scriptsize(0.678--0.762)}  \\
Virchow2                 & 0.753~~{\scriptsize(0.716--0.789)}  & 0.743~~{\scriptsize(0.699--0.786)} & 0.796~~{\scriptsize(0.761--0.830)} & 0.736~~{\scriptsize(0.694--0.775)}  \\
H-optimus-1              & 0.763~~{\scriptsize(0.727--0.799)}  & 0.773~~{\scriptsize(0.729--0.813)} & 0.823~~{\scriptsize(0.791--0.853)} & 0.743~~{\scriptsize(0.701--0.785)}  \\
Distilled ViT-B          & 0.766~~{\scriptsize(0.729--0.803)}  & 0.772~~{\scriptsize(0.728--0.812)} & 0.822~~{\scriptsize(0.789--0.853)} & 0.757~~{\scriptsize(0.715--0.796)}  \\
Distilled ViT-S          & 0.710~~{\scriptsize(0.673--0.748)}  & 0.748~~{\scriptsize(0.708--0.786)} & 0.780~~{\scriptsize(0.747--0.811)} & 0.688~~{\scriptsize(0.644--0.731)}  \\
Distilled ViT-T          & 0.765~~{\scriptsize(0.728--0.800)}  & 0.756~~{\scriptsize(0.710--0.797)} & 0.817~~{\scriptsize(0.784--0.848)} & 0.748~~{\scriptsize(0.706--0.787)}  \\
\bottomrule\bottomrule
\end{tabular}
}
\caption{Results of the diagnostic category prediction task with clinical features as additional input on the LUMC dataset. 95\% CIs are reported in parentheses.}
\label{tab:diagnostic_category_LUMC_clinical}
\end{table}

\begin{table}[H]
\centering
\resizebox{0.75\textwidth}{!}{%
\begin{tabular}{@{}ccccc@{}}
\toprule\toprule
\multirow{2}{*}{Foundation model} & \multicolumn{3}{c}{F1-score}                                    & \multirow{2}{*}{Accuracy}                                    \\ \cmidrule(l){2-4} 
                       & Micro avg.           & Macro avg.          & Weighted avg.       & \\ \midrule
ImageNet-21K             & 0.372~~{\scriptsize(0.234--0.513)}  & 0.295~~{\scriptsize(0.188--0.397)} & 0.378~~{\scriptsize(0.229--0.539)} & 0.361~~{\scriptsize(0.222--0.528)} \\
DINOv2 LVD-142M         & 0.634~~{\scriptsize(0.488--0.775)}  & 0.626~~{\scriptsize(0.442--0.768)} & 0.677~~{\scriptsize(0.523--0.813)} & 0.611~~{\scriptsize(0.444--0.750)} \\
Melan-DINOv2            & 0.732~~{\scriptsize(0.583--0.872)}  & 0.686~~{\scriptsize(0.478--0.863)} & 0.764~~{\scriptsize(0.586--0.911)} & 0.750~~{\scriptsize(0.583--0.889)} \\ 
CONCHv1.5               & 0.780~~{\scriptsize(0.652--0.897)}  & 0.807~~{\scriptsize(0.643--0.925)} & 0.829~~{\scriptsize(0.696--0.934)} & 0.778~~{\scriptsize(0.639--0.889)} \\
UNI2-h                  & 0.738~~{\scriptsize(0.600--0.872)}  & 0.763~~{\scriptsize(0.587--0.893)} & 0.805~~{\scriptsize(0.670--0.918)} & 0.750~~{\scriptsize(0.611--0.889)} \\
Virchow2                & 0.786~~{\scriptsize(0.667--0.900)}  & 0.772~~{\scriptsize(0.611--0.890)} & 0.819~~{\scriptsize(0.685--0.931)} & 0.778~~{\scriptsize(0.639--0.917)} \\
H-optimus-1             & 0.805~~{\scriptsize(0.667--0.946)}  & 0.802~~{\scriptsize(0.619--0.933)} & 0.851~~{\scriptsize(0.713--0.958)} & 0.833~~{\scriptsize(0.694--0.944)} \\
Distilled ViT-B         & 0.805~~{\scriptsize(0.667--0.946)}  & 0.812~~{\scriptsize(0.632--0.952)} & 0.853~~{\scriptsize(0.732--0.957)} & 0.833~~{\scriptsize(0.694--0.944)} \\
Distilled ViT-S         & 0.714~~{\scriptsize(0.568--0.868)}  & 0.724~~{\scriptsize(0.547--0.862)} & 0.774~~{\scriptsize(0.626--0.902)} & 0.750~~{\scriptsize(0.611--0.889)} \\
Distilled ViT-T         & 0.707~~{\scriptsize(0.548--0.865)}  & 0.689~~{\scriptsize(0.494--0.847)} & 0.746~~{\scriptsize(0.576--0.895)} & 0.750~~{\scriptsize(0.611--0.889)} \\
\bottomrule\bottomrule
\end{tabular}
}
\caption{Results of the diagnostic category prediction task with clinical features as additional input on the MDACC dataset. 95\% CIs are reported in parentheses.}
\label{tab:diagnostic_category_MDACC_clinical}
\end{table}

\newpage

\begin{table}[H]
\centering
\resizebox{0.53\textwidth}{!}{%
\begin{tabular}{@{}llc@{}}
\toprule\toprule
\multicolumn{2}{c}{Hyperparameter}                   & Value        \\ \midrule
\multicolumn{2}{l}{ViT architecture}                 &              \\ \midrule
 & Patch size                                        & 14$\,\times\,$14           \\
 & Depth                                             & 24           \\
 & Heads                                             & 16           \\
 & MLP ratio                                         & 4            \\
 & Embedding dimension                               & 1,024        \\
 & Feed forward layer                                & MLP          \\
 & Activation function                               & GELU         \\ \midrule
\multicolumn{2}{l}{Projection head}                  &              \\ \midrule
 & Separate DINO and iBOT projection head            & \ding{56}         \\
 & Hidden dimension                                  & 2,048        \\
 & Bottleneck dimension                              & 256          \\
 & Output dimension                                  & 65,536       \\
 & Batch normalization                               & \ding{56}        \\
 & Frozen last layer iterations                      & 1,250         \\ \midrule
\multicolumn{2}{l}{Loss}                             &              \\ \midrule
 & Centering method                                  & Softmax      \\
 & Center momentum                                   & 0.9          \\
 & Teacher temperature (start)                       & 0.04         \\
 & Teacher temperature (end)                         & 0.07         \\
 & Teacher temperature warmup iterations             & 37,500       \\
 & DINO loss weight                                  & 1.0          \\
 & iBOT loss weight                                  & 1.0          \\
 & KoLeo regularization                              & \ding{51}         \\
 & KoLeo weight                                      & 0.1          \\ \midrule
\multicolumn{2}{l}{Training}                         &              \\ \midrule
 & Optimizer                                         & AdamW        \\
 & Betas                                             & (0.9, 0.999) \\
 & Learning rate schedule                            & Cosine       \\
 & Learning rate (start)                             & 0            \\
 & Learning rate (post-warmup)                       & 4$\,\cdot\,$10\textsuperscript{-3}       \\
 & Learning rate (final)                             & 1$\,\cdot\,$10\textsuperscript{-6}       \\
 & Learning rate layerwise decay                     & 0.9          \\
 & Learning rate multiplier patch embedding   layers & 0.2          \\
 & Learning rate scale method                        & Square root  \\
 & Reference batch size                              & 1,024        \\
 & Learning rate warmup iterations                   & 12,500       \\
 & Weight decay (start)                              & 0.04         \\
 & Weight decay (end)                                & 0.4          \\
 & Gradient clipping max norm                        & 3.0          \\
 & Batch size                                        & 2,048        \\
 & Precision                                         & bf16-mixed   \\
 & Teacher momentum (start)                          & 0.992        \\
 & Teacher momentum (end)                            & 1.0          \\
& Epochs                                             & 1            \\
 & Max iterations                                    & 118,150      \\  \midrule
\multicolumn{2}{l}{Data}       &              \\ \midrule
 & Global crop number                                & 2            \\
 & Global crop size                                  & 224$\,\times\,$224          \\
 & Local crop number                                 & 8            \\
 & Local crop size                                   & 96$\,\times\,$96           \\
 & Min masking ratio                                 & 0.1          \\
 & Max masking ratio                                 & 0.5          \\
 & Masking probability                               & 0.5          \\
 & High-resolution finetuning                        & \ding{56}    \\
 \bottomrule\bottomrule
\end{tabular}
}
\caption{Hyperparameters for DINOv2 pretraining.}
\label{tab:dinov2_hyperparameters}
\end{table}

\newpage

\begin{table}[H]
\centering
\resizebox{0.53\textwidth}{!}{%
\begin{tabular}{@{}llccc@{}}
\toprule\toprule
\multicolumn{2}{c}{Hyperparameter}                 & \multicolumn{3}{c}{Value}                                    \\ \midrule
\multicolumn{2}{l}{ViT architecture}       & ViT-Base & ViT-Small & ViT-Tiny                                \\ \midrule
 & Patch size                                      & 14       & 14        & 14                                      \\
 & Depth                                           & 12       & 12        & 12                                      \\
 & Heads                                           & 12       & 6         & 3                                       \\
 & MLP ratio                                       & 4        & 4         & 4                                       \\
 & Embedding dimension                             & 768      & 384       & 192                                     \\
 & Feed forward layer                              & MLP      & MLP       & MLP                                     \\
 & Activation function                             & GELU     & GELU      & GELU                                    \\ \midrule
\multicolumn{2}{l}{Projection head}                & \multicolumn{3}{c}{}                                         \\ \midrule
 & Separate projection heads       & \multicolumn{3}{c}{\ding{51}}                                      \\
 & Output dimension                                & \multicolumn{3}{c}{1,536}                                     \\ \midrule
\multicolumn{2}{l}{Loss} & \multicolumn{3}{c}{} \\ \midrule
 & Teacher queue size                              & \multicolumn{3}{c}{8,192}                                     \\
 & Temperature (global)                            & \multicolumn{3}{c}{0.07}                                     \\
 & Temperature (local)                             & \multicolumn{3}{c}{0.07}                                     \\
 & Global loss weight                              & \multicolumn{3}{c}{1.0}                                      \\
 & Local loss weight                               & \multicolumn{3}{c}{1.0}                                      \\ \midrule
\multicolumn{2}{l}{Training}                       & \multicolumn{3}{c}{}                                         \\ \midrule
 & Optimizer                                       & \multicolumn{3}{c}{AdamW}                                    \\
 & Betas                                           & \multicolumn{3}{c}{(0.9, 0.999)}                             \\
 & Learning rate schedule                          & \multicolumn{3}{c}{Cosine}             \\
 & Learning rate (start)                           & \multicolumn{3}{c}{0}                                        \\
 & Learning rate (post-warmup)                     & \multicolumn{3}{c}{5$\,\cdot\,$10\textsuperscript{-4}}                       \\
 & Learning rate (final)                           & \multicolumn{3}{c}{5$\,\cdot\,$10\textsuperscript{-7}}                       \\
 & Learning rate scale method                      & \multicolumn{3}{c}{Square root}                              \\
 & Reference batch size                            & \multicolumn{3}{c}{1,536}                                     \\
 & Learning rate warmup iterations                 & \multicolumn{3}{c}{47,260}                   \\
 & Weight decay                                    & \multicolumn{3}{c}{0.04}                          \\
 & Gradient clipping max norm                      & \multicolumn{3}{c}{1.0}                                      \\
 & Batch size                                      & \multicolumn{3}{c}{512}                                      \\
 & Precision                                       & \multicolumn{3}{c}{bf16-mixed}                           \\
 & Epochs                                          & \multicolumn{3}{c}{1}                                        \\
 & Max iterations                                  & \multicolumn{3}{c}{472,600}                            \\ \midrule
\multicolumn{2}{l}{Data}                           & \multicolumn{3}{c}{}                                         \\ \midrule
 & Number of views                                 & \multicolumn{3}{c}{1}                                        \\
 & Input size                                      & \multicolumn{3}{c}{224 $\times$ 224}                         \\       
 & Mixup        & \multicolumn{3}{c}{\ding{51}}                                      \\
\bottomrule\bottomrule
\end{tabular}
}
\caption{Hyperparameters for knowledge distillation.}
\label{tab:knowledge_distillation_hyperparameters}
\end{table}

\end{document}